\pdfoutput=1
\documentclass{article}

\usepackage{microtype}
\usepackage{graphicx}
\usepackage{subcaption}
\usepackage{booktabs}
\usepackage{multirow}
\usepackage{tabularx}
\usepackage{placeins}
\usepackage{enumitem}
\setlist{nosep, leftmargin=1.35em}
\usepackage[table]{xcolor}
\usepackage{hyperref}

\usepackage[preprint]{icml2026}

\usepackage{amsmath}
\usepackage{amssymb}
\usepackage{mathtools}
\usepackage{amsthm}
\usepackage[capitalize,noabbrev]{cleveref}

\definecolor{grspblue}{HTML}{EEF4FE}
\definecolor{grspink}{HTML}{1446A0}
\definecolor{gainpos}{HTML}{0E6B5C}

\theoremstyle{plain}
\newtheorem{theorem}{Theorem}
\newtheorem{proposition}[theorem]{Proposition}

\newtheorem{corollary}{Corollary}[theorem]
\theoremstyle{definition}

\theoremstyle{remark}
\newtheorem{remark}{Remark}

\newcommand{\method}{\textsc{GRSP}}
\newcommand{\Rgen}{R_{\mathrm{gen}}}
\newcommand{\Rpass}{R_{\mathrm{pass}}}
\newcommand{\Vmeta}{V_{\mathrm{meta}}}
\newcommand{\Deval}{\mathcal{D}_{\mathrm{eval}}}
\newcommand{\Bank}{\mathcal{B}}
\newcommand{\E}{\mathbb{E}}
\newcommand{\Prob}{\mathbb{P}}

\icmltitlerunning{Making Self-Play Generalize for LLM Recursive Self-Improvement}

\makeatletter
\renewcommand{\ICML@preprint}{\textit{Preprint.}}
\renewcommand{\printAffiliationsAndNotice}[1]{\global\icml@noticeprintedtrue%
  \stepcounter{@affiliationcounter}%
  {\let\thefootnote\relax\footnotetext{\hspace*{-\footnotesep}\ificmlshowauthors #1\fi%
      \forloop{@affilnum}{1}{\value{@affilnum} < \value{@affiliationcounter}}{%
        \textsuperscript{\arabic{@affilnum}}\csname @affilname\the@affilnum\endcsname%
        \ifnum\value{@affilnum}<\numexpr\value{@affiliationcounter}-1\relax{ } \fi%
      }.%
      \ { }\texttt{duanxiaoxian2026@ia.ac.cn}.
      \ \\
      \Notice@String
    }
  }
}
\makeatother

\begin{document}

\twocolumn[
  \icmltitle{Making Self-Play Generalize for LLM Recursive Self-Improvement}

  \icmlsetsymbol{equal}{*}

  \begin{icmlauthorlist}
    \icmlauthor{Xiaoxian Duan}{cas,zgc}
  \end{icmlauthorlist}

  \icmlaffiliation{cas}{Institute of Automation, Chinese Academy of Sciences, Beijing, China}
  \icmlaffiliation{zgc}{Zhongguancun Academy, Beijing, China}

  \icmlkeywords{Large Language Models, Self-Play, Reinforcement Learning, Recursive Self-Improvement, Generalization}

  \vskip 0.3in
]

\printAffiliationsAndNotice{}

%%%%%%%%%%%%%%%%%%%%%%%%%%%%%%%%%%%%%%%%%%%%%%%%%%%%%%%%%%%%%%%%%%%%%%%%%%%%%%%
% ABSTRACT
%%%%%%%%%%%%%%%%%%%%%%%%%%%%%%%%%%%%%%%%%%%%%%%%%%%%%%%%%%%%%%%%%%%%%%%%%%%%%%%
\begin{abstract}
Autonomous self-play offers a scalable path beyond human-curated data for LLM recursive self-improvement (RSI), yet existing methods reward proposers solely for matching an intermediate solver pass rate ($\approx 50\%$).
We show that this difficulty-only objective suffers from \emph{directional blindness}: under binary policy-gradient updates, pass rate controls only the reward-variance prefactor $\sqrt{p(1-p)}$ (which cancels under GRPO advantage normalization) while imposing zero constraint on alignment with out-of-distribution (OOD) target gradients.
We introduce \textbf{Generalization-Rewarded Self-Play (\method)}, a domain-agnostic RSI paradigm that rewards a direct cross-task generalization signal $\Rgen$: the Top-$k$ tail log-probability gain induced on unseen hard frontier probes via a shared-prefix KV-cache.
Theoretically, $\Rgen$ acts as a forward meta-gradient proxy (validated against depth-spanning attention fast-weight gradients across 12 evenly spaced layers of all 36 blocks at $\sim\!100\times$ lower cost: $r=+0.407, p=1.8\!\times\!10^{-4}$), and our \emph{Sparse-Transfer Dilution Law} shows why full-panel averaging collapses as $s/\sqrt{M}\!\to\!0$ while Top-$k$ truncation preserves $\Omega(\sqrt{M/s})$ SNR.
Evaluated on mathematical and coding testbeds over 5 rounds, \method{} lifts 5-benchmark math OOD average on Qwen3-8B from $45.83\%$ to $62.80\%$ ($+7.14\%$ over R-Zero, surpassing 10-round R-Zero in half the rounds), transfers to GLM-4-9B-0414 ($+6.56\%$ over R-Zero), code self-play ($+3.80\%$ over AZR), zero-human self-bootstrapped probes ($65.40\%$), and code-guided math ($60.38\%$), while scaling collapse-free over 23 rounds to $66.00\%$ math, $67.98\%$ zero-shot code, and $80.0\%/66.7\%$ AIME\,24/25 Pass@32.
\end{abstract}

%%%%%%%%%%%%%%%%%%%%%%%%%%%%%%%%%%%%%%%%%%%%%%%%%%%%%%%%%%%%%%%%%%%%%%%%%%%%%%%
% 1. INTRODUCTION
%%%%%%%%%%%%%%%%%%%%%%%%%%%%%%%%%%%%%%%%%%%%%%%%%%%%%%%%%%%%%%%%%%%%%%%%%%%%%%%
\section{Introduction}
\label{sec:intro}

Post-training large language models (LLMs) with verifiable rewards (RLVR) has unlocked major capability gains \citep{guo2025deepseekr1,team2025kimi,yu2025dapo}, yet it remains fundamentally bounded by static, human-curated task collections whose scale lags behind growing compute budgets.
Self-play offers a general paradigm for \textbf{recursive self-improvement (RSI)}: a \emph{proposer} synthesizes new tasks, a \emph{solver} attempts and verifies them, and both policies co-evolve autonomously without human supervision \citep{zhao2025azr,huang2026rzero}.

\begin{figure*}[t]
  \centering
  \includegraphics[width=0.91\textwidth]{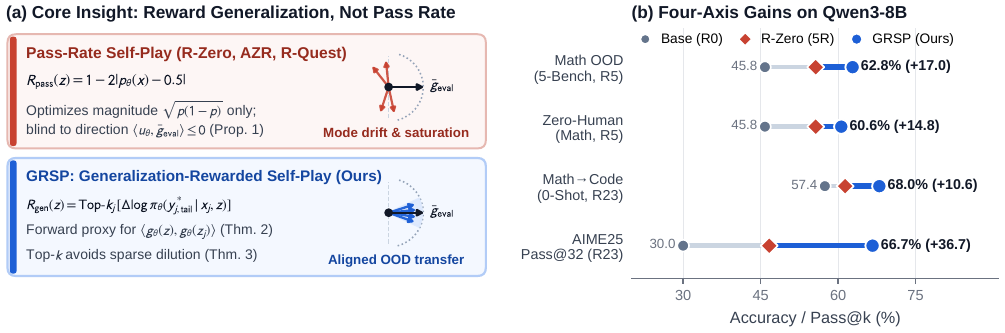}
  \vspace{-0.6em}
  \caption{\textbf{Overview of \method{}.}
  \emph{(a)} Pass-rate self-play optimizes only the reward-variance prefactor $\sqrt{p(1-p)}$ while remaining blind to transfer direction (\Cref{prop:blindness}). \method{} instead rewards one-shot cross-task generalization gain $\Rgen$, aligning self-proposed tasks with OOD meta-gradients (\Cref{thm:proxy,thm:dilution}).
  \emph{(b)} On Qwen3-8B, \method{} delivers consistent gains over Base and R-Zero across 5-round math OOD, 100\% zero-human self-play, zero-shot Math$\to$Code transfer (final R23), and AIME\,25 Pass@32 capacity expansion.}
  \label{fig:teaser}
  \vspace{-0.6em}
\end{figure*}

Despite its promise, current LLM self-play frequently plateaus or drifts after only a few iterations.
A common diagnosis blames generation quality---assuming models fail to invent sufficiently challenging tasks.
We argue instead that the bottleneck is structural: \textbf{existing self-play optimizes the wrong objective}.
Representative systems such as R-Zero \citep{huang2026rzero} and Absolute Zero Reasoner (AZR) \citep{zhao2025azr} reward the proposer for targeting a $50\%$ solver pass rate, $\Rpass(z) = 1 - 2|p_\theta(x) - 0.5|$.
While intermediate difficulty ensures non-zero rollout variance, we prove in \Cref{prop:blindness} that pass rate captures only the scalar \emph{reward-variance prefactor} $\sqrt{p(1-p)}$ (which cancels under GRPO std-normalization) while remaining completely blind to transfer \emph{direction} relative to unseen target tasks (\Cref{fig:teaser}a).
Consequently, a proposer rewarded solely by pass rate can satisfy $p_\theta \approx 0.5$ via narrow, repetitive templates whose updates are orthogonal---or even negatively correlated---with genuine OOD capability growth.

To overcome directional blindness, we propose \textbf{Generalization-Rewarded Self-Play (\method)}, a general RSI framework that directly optimizes \emph{cross-task generalization gain}.
Given a verified self-proposed pair $z=(x, y^*)$, \method{} places $z$ in a shared-prefix KV-cache and evaluates $\Delta_j(z)$---the log-probability improvement on the solution tail of unseen hard frontier probes $q_j \in \Bank$.
Building on the implicit gradient descent view of in-context attention \citep{vonoswald2023transformers,dai2023why,ahn2023transformers}, we show that $\Delta_j(z)$ serves as a zeroth-order forward proxy for first-order meta-gradient alignment $\langle g_\theta(z), g_\theta(q_j)\rangle$ (\Cref{thm:proxy}), requiring a single forward pass with shared-prefix KV reuse ($\sim\!100\times$ faster than backward TracIn attribution \citep{pruthi2020tracin}).
Crucially, because cross-task transfer across diverse capabilities is structurally sparse---any single task activates only a small subset $s \ll M$ of structurally related probes---we prove a \textbf{Sparse-Transfer Dilution Law} (\Cref{thm:dilution}): averaging $\Delta_j$ across all $M$ probes dilutes signal-to-noise ratio as $s/\sqrt{M} \to 0$ (and can flip sign under context-length drift), whereas Top-$k$ truncation preserves a $\Theta(\sqrt{M/s})$ SNR advantage.
\method{} closes the RSI loop by updating the proposer via reward-weighted regression (RWR) on positive $\Rgen$ and updating the solver via GRPO on Top-60\% high-$\Rgen$ tasks, while rolling the frontier bank forward with newly discovered hard probes.

\textbf{Contributions.} Our work makes three contributions:
\begin{enumerate}
  \item \textbf{Theory (\Cref{sec:method}):} We formalize pass-rate directional blindness (\Cref{prop:blindness}), derive shared-prefix KV-cache gain $\Rgen$ as a forward meta-gradient proxy (\Cref{thm:proxy}, $r=+0.407, p=1.8\!\times\!10^{-4}$ vs.\ $-0.037$ for pass-rate), and prove the Sparse-Transfer Dilution Law motivating Top-$k$ truncation (\Cref{thm:dilution}).
  \item \textbf{Algorithm (\Cref{alg:grsp}):} \method{} couples $\Rgen$-weighted proposer RWR, Top-60\% solver GRPO, and rolling frontier banks across seeded, zero-human, and cross-domain probes without external reward models.
  \item \textbf{Empirical validation (\Cref{sec:exp}):} Across Qwen3-8B and GLM-4-9B-0414, \method{} surpasses pass-rate baselines on math ($+7.14\%$/$+6.56\%$) and code ($+3.80\%$), scales collapse-free over 23 rounds to $66.00\%$ math and $67.98\%$ zero-shot code, expands Pass@32 to $80.0\%/66.7\%$, and compresses CoT by $19\%$.
\end{enumerate}

%%%%%%%%%%%%%%%%%%%%%%%%%%%%%%%%%%%%%%%%%%%%%%%%%%%%%%%%%%%%%%%%%%%%%%%%%%%%%%%
% 2. RELATED WORK
%%%%%%%%%%%%%%%%%%%%%%%%%%%%%%%%%%%%%%%%%%%%%%%%%%%%%%%%%%%%%%%%%%%%%%%%%%%%%%%
\section{Related Work}
\label{sec:related}

\textbf{RLVR and Capability Expansion.}
Outcome-based RL drives strong generalizable capabilities in DeepSeekMath/GRPO \citep{shao2024deepseekmath}, DeepSeek-R1 \citep{guo2025deepseekr1}, Kimi k1.5 \citep{team2025kimi}, DAPO \citep{yu2025dapo}, and Dr.\ GRPO \citep{liu2025drgrpo}, alongside test-time scaling \citep{muennighoff2025s1}.
Addressing whether RL expands genuine model capacity beyond Pass@1 \citep{yue2025passk}, our Pass@32 and cross-domain transfer results confirm true capability boundary expansion.

\textbf{Self-Play and Self-Evolving LLMs.}
Moving beyond fixed-prompt self-training \citep{zelikman2022star,singh2024restem,chen2024spin,qu2024rise} and self-generated programming puzzles \citep{haluptzok2022language}, asymmetric self-play \citep{sukhbaatar2018intrinsic} has been adapted to LLMs via AZR \citep{zhao2025azr} and R-Zero \citep{huang2026rzero}, both rewarding proposers solely for intermediate pass-rate difficulty ($\approx 50\%$). \method{} replaces local difficulty with cross-problem transfer to unseen frontier probes.

\textbf{Meta-Gradients and In-Context Learning.}
Gradient-alignment data attribution \citep{finn2017maml,pruthi2020tracin,xia2024less} is accurate but too costly for online self-play.
Building on implicit in-context gradients \citep{vonoswald2023transformers,dai2023why,ahn2023transformers} and offline in-context data attribution \citep{jiao2025incontext}, \method{} advances in-context probing from static dataset scoring to online closed-loop proposer optimization, rolling frontier probes, sparse Top-$k$ dilution theory, and cross-domain transfer.

\begin{figure*}[t]
  \centering
  \includegraphics[width=0.98\textwidth]{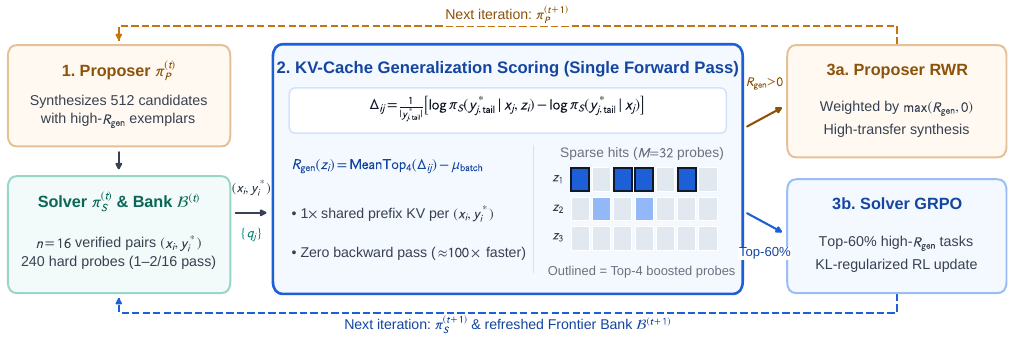}
  \vspace{-0.5em}
  \caption{\textbf{The \method{} self-play architecture.}
  Each verified candidate $(x_i, y_i^*)$ is prefilled once in a shared KV-cache and scored against $M=32$ hard frontier probes $\{q_j\}$ via Top-4 post-thinking tail log-probability gain ($\sim\!100\times$ faster than backward TracIn). The resulting $\Rgen$ drives Proposer RWR and Top-60\% Filtered Solver GRPO, while newly discovered edge problems ($1\text{--}2/16$ pass rate) refresh the rolling Frontier Bank $\Bank^{(t+1)}$.}
  \label{fig:method}
  \vspace{-0.4em}
\end{figure*}

%%%%%%%%%%%%%%%%%%%%%%%%%%%%%%%%%%%%%%%%%%%%%%%%%%%%%%%%%%%%%%%%%%%%%%%%%%%%%%%
% 3. METHODOLOGY & THEORY
%%%%%%%%%%%%%%%%%%%%%%%%%%%%%%%%%%%%%%%%%%%%%%%%%%%%%%%%%%%%%%%%%%%%%%%%%%%%%%%
\section{Generalization-Rewarded Self-Play (\method)}
\label{sec:method}

\subsection{Setup and Directional Blindness of Pass-Rate Rewards}
\label{sec:prop1}

Let $\pi_\theta$ denote the solver policy and $q_\phi$ denote the proposer policy.
At each iteration, the proposer generates candidate tasks $x \sim q_\phi(\cdot)$, and the solver samples $n$ rollouts to obtain a verified task-solution pair $z = (x, y^*)$ (via majority voting in math or unit-test execution in code) with empirical pass rate $p_\theta(x) = \Prob_{y \sim \pi_\theta(\cdot\mid x)}[\mathrm{ver}(x, y)=1]$.
Let $\Deval$ denote the target OOD task distribution and $\mathcal{L}(\theta; z')$ the negative log-likelihood loss on $z' \in \Deval$.
Under a single policy-gradient step $\theta' = \theta + \eta g_\theta(z)$ with $g_\theta(z) = -\nabla_\theta \mathcal{L}(\theta; z)$, the \emph{true first-order meta-generalization value} of training on $z$ is \citep{pruthi2020tracin}:
\begin{align}
\label{eq:vmeta}
\Vmeta(z; \theta) &\triangleq \E_{z' \sim \Deval}\!\left[\mathcal{L}(\theta; z') - \mathcal{L}(\theta + \eta g_\theta(z); z')\right] \nonumber \\
&= \eta\,\langle g_\theta(z), \bar{g}_{\mathrm{eval}}\rangle + O(\eta^2),
\end{align}
where $\bar{g}_{\mathrm{eval}} = \E_{z'\sim\Deval}[g_\theta(z')]$.
A self-proposed task is genuinely valuable if and only if its update aligns positively with $\bar{g}_{\mathrm{eval}}$.

\begin{proposition}[Directional Blindness of Pass-Rate Rewards]
\label{prop:blindness}
Under binary $0/1$ outcome rewards $r \in \{0,1\}$ with baseline $p_\theta(x)$ (as in REINFORCE), the expected policy gradient on candidate $z=(x, y^*)$ admits the exact factorization
\begin{equation}
\label{eq:prop1}
\begin{aligned}
\Vmeta(z; \theta) &= \eta \underbrace{\sqrt{p_\theta(x)(1 - p_\theta(x))}}_{\text{Reward-Variance Prefactor}} \cdot \underbrace{\langle u_\theta(z),\, \bar{g}_{\mathrm{eval}}\rangle}_{\text{Transfer Alignment}} \\
&\quad + O(\eta^2),
\end{aligned}
\end{equation}
where $u_\theta(z) \triangleq \E[(r - p_\theta)\nabla_\theta \log \pi_\theta(y\mid x)] / \sqrt{p_\theta(x)(1-p_\theta(x))}$ is the variance-normalized policy gradient.
Moreover, under standard GRPO advantage normalization $(r - p_\theta)/\sqrt{p_\theta(1-p_\theta)+\epsilon}$, even the $\sqrt{p_\theta(1-p_\theta)}$ prefactor cancels for any $0 < p_\theta < 1$.
\end{proposition}

\begin{corollary}[Mode-Bias Trap]
\label{cor:modebias}
Whether advantages are variance-normalized or not, maximizing any pass-rate reward such as $\Rpass(z) = 1 - 2|p_\theta(x) - 0.5|$ imposes zero constraint on the transfer alignment $\langle u_\theta(z), \bar{g}_{\mathrm{eval}}\rangle$.
Whenever low-complexity, non-transferable task templates achieve $p_\theta \approx 0.5$ at lower generation cost for $q_\phi$, the proposer converges to misaligned modes ($\langle u_\theta, \bar{g}_{\mathrm{eval}}\rangle \le 0$).
\end{corollary}

The proof is given in \Cref{app:proofs}.
\Cref{prop:blindness} explains why pass-rate self-play can exhibit healthy $50\%$ training accuracy while stagnating on OOD benchmarks: difficulty controls \emph{how large} a step is, not \emph{where} it points.

\begin{figure*}[t]
  \centering
  \includegraphics[width=0.84\textwidth]{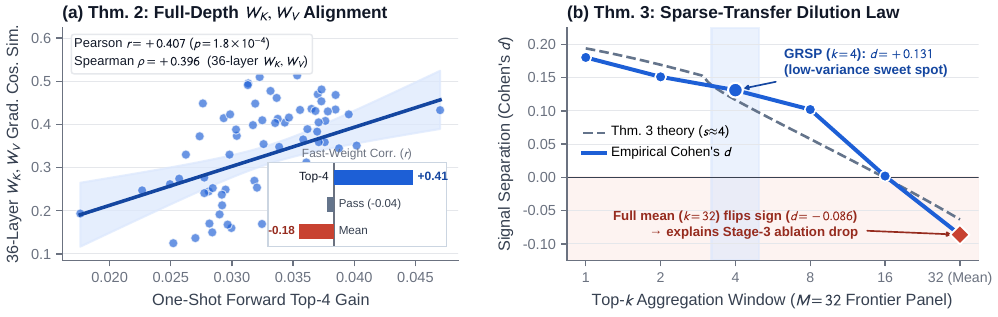}
  \vspace{-0.5em}
  \caption{\textbf{Empirical verification of \Cref{thm:proxy,thm:dilution} on Qwen3-8B.}
  \emph{(a)} Across $80$ self-proposed tasks $\times 32$ frontier probes, forward Top-4 gain aligns strongly with exact attention fast-weight ($W_K, W_V$) gradients across 12 evenly spaced layers spanning all 36 blocks ($r=+0.407, p=1.8\!\times\!10^{-4}$; Spearman $\rho=+0.396$), whereas $50\%$ pass-rate ($r=-0.037$) and full-mean ($r=-0.181$) fail to align positively.
  \emph{(b)} Empirical Cohen's $d$ closely tracks \Cref{thm:dilution}'s $s$-sparse dilution curve ($s\approx 4$): Top-4 preserves strong separation ($+0.131$) while full mean ($k=32$) flips sign ($-0.086$).}
  \label{fig:theory}
  \vspace{-0.4em}
\end{figure*}

\subsection{Forward Meta-Gradient Proxy via Shared-Prefix KV-Cache}
\label{sec:thm2}

Computing $\Vmeta(z;\theta)$ directly via backpropagation requires one backward pass per candidate task, which is infeasible for hundreds of proposals per round.
Instead, let $\Bank = \{q_j = (x_j, y_j^*)\}_{j=1}^M$ be a panel of $M$ hard frontier probes ($M=32$ sampled per round from a bank of $240$ hard problems near the solver's capability boundary).
For each candidate $z=(x, y^*)$, we place $z$ as an in-context demonstration in a shared KV-cache prefix and measure the token-averaged log-probability gain on the \emph{post-thinking derivation tail} $y_{j,\mathrm{tail}}^*$ (the final reasoning steps after \texttt{</think>}):
\begin{equation}
\label{eq:delta}
\begin{aligned}
\Delta_j(z) \triangleq \frac{1}{|y_{j,\mathrm{tail}}^*|} \Big[&\log \pi_\theta(y_{j,\mathrm{tail}}^* \mid x_j, z) \\
&- \log \pi_\theta(y_{j,\mathrm{tail}}^* \mid x_j)\Big].
\end{aligned}
\end{equation}

\begin{theorem}[Forward In-Context Gain as a Meta-Gradient Proxy]
\label{thm:proxy}
Under the local linearization of Transformer self-attention as an implicit fast-weight gradient step \citep{vonoswald2023transformers,dai2023why,ahn2023transformers}, conditioning $\pi_\theta$ on prefix demonstration $z=(x, y^*)$ induces an implicit update $\Delta W_{\mathrm{ICL}}(z) = -\alpha \nabla_W \mathcal{L}_{\mathrm{fast}}(W; z)$ with step size $\alpha > 0$.
A first-order Taylor expansion on probe $q_j$ yields
\begin{equation}
\label{eq:thm2}
\Delta_j(z) = \alpha\,\langle g_{\mathrm{fast}}(z),\, g_{\mathrm{fast}}(q_j)\rangle + O(\alpha^2),
\end{equation}
where $g_{\mathrm{fast}}$ denotes the fast-weight gradient.
Moreover, restricting evaluation to the derivation tail $y_{j,\mathrm{tail}}^*$ suppresses shared boilerplate formatting gradients $g_{\mathrm{fmt}}$ that dominate solution prefixes, increasing projection fidelity onto transferable reasoning skills.
\end{theorem}

\begin{corollary}[Computational Speedup]
\label{cor:speedup}
By caching the prefix KV states of $z$ once and evaluating $M$ probe suffixes in parallel without backpropagation, computing $\{\Delta_j(z)\}_{j=1}^M$ reduces scoring from $O(N_{\mathrm{cand}}\cdot C_{\mathrm{bwd}})$ to pure forward inference ($\sim\!2$ min per round for $512$ candidates, $\sim\!100\times$ faster than backward TracIn).
\end{corollary}

\begin{remark}[Scope of the Proxy Approximation]
\label{rem:proxy}
We position \Cref{thm:proxy} as a \emph{local first-order proxy} motivated by linear-attention theory rather than claiming exact equivalence across deep nonlinear Transformer blocks; we validate it directly against exact parameter-space gradients on Qwen3-8B below.
\end{remark}

\textbf{Empirical Verification of \Cref{thm:proxy} and Real GRPO Transfer.}
Across $12$ evenly spaced layers spanning all $36$ blocks' attention fast-weight projections ($W_K, W_V$) on Qwen3-8B ($80$ tasks $\times 32$ probes, $N=2{,}560$ pairs; \Cref{fig:theory}a, \Cref{tab:proxies}), forward Top-4 gain aligns strongly with exact fast-weight gradients (\textbf{cos.\ $r=+0.4068, p=1.8\!\times\!10^{-4}$, $\rho=+0.3955$}; raw inner product $r=+0.3054, \rho=+0.3759$), and pairwise tail-only $\Delta_j(z)$ attains \textbf{$\rho=+0.2848$ ($p<10^{-48}$)} ($2\times$ full-sequence $\rho=+0.1447$), whereas $50\%$ pass-rate ($r=-0.0365$) and full-mean ($r=-0.1808$) show no positive alignment.
Stripping formatting preserves $\Rgen$ ($r=0.9128$; 32-probe corr.\ $0.9801$), whereas swapping content collapses correlation ($r=-0.0574$).
Most directly, running identical 20-step GRPO updates from the same checkpoint ($51.56\%$) on difficulty-matched High-, Mid-, and Low-$\Rgen$ tertiles ($N=147$ each, mean pass rate $0.41\text{--}0.42$; \Cref{tab:causal_grpo}) yields monotonic OOD gains: \textbf{$57.61\%$ vs.\ $56.25\%$ vs.\ $56.14\%$} (AIME\,24 \textbf{$41.88\%$ vs.\ $36.88\%$ vs.\ $36.04\%$}, Pass@16 \textbf{$66.7\%$ vs.\ $56.7\%$ vs.\ $50.0\%$}).

\subsection{Sparse-Transfer Dilution Law and Top-$k$ Aggregation}
\label{sec:thm3}

\begin{figure*}[t]
  \centering
  \includegraphics[width=0.78\textwidth]{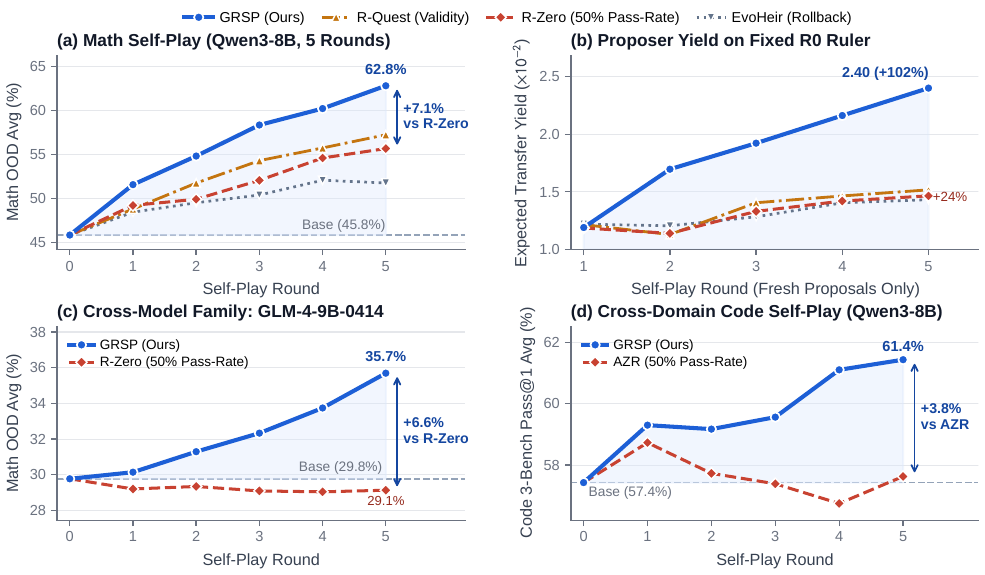}
  \vspace{-0.6em}
  \caption{\textbf{Main 5-round self-play results across model families and domains.}
  \emph{(a)} On Qwen3-8B math, \method{} reaches $62.8\%$ ($+7.1\%$ over R-Zero).
  \emph{(b)} Measured on a frozen Round-0 ruler (fresh proposals only), \method{} doubles expected proposer transfer yield ($+102\%$) vs.\ $+18\%\text{--}25\%$ for pass-rate baselines.
  \emph{(c)} On GLM-4-9B-0414, \method{} climbs monotonically to $35.7\%$ ($+6.6\%$ over R-Zero, which stagnates at $29.1\%$).
  \emph{(d)} On Qwen3-8B code self-play, \method{} reaches $61.4\%$ ($+3.8\%$ over AZR).}
  \label{fig:main}
  \vspace{-0.4em}
\end{figure*}

Given the $M$-dimensional transfer vector $(\Delta_1(z), \dots, \Delta_M(z))$, how should we aggregate it into a scalar reward?
A naive choice is the full panel mean $\hat{R}_{\mathrm{mean}}(z) = \frac{1}{M}\sum_{j=1}^M \Delta_j(z)$.
However, realistic reasoning frontiers span diverse subfields (number theory, combinatorics, algebra, geometry, dynamic programming).
A high-value candidate problem transfers strongly to the $s \ll M$ structurally related probes (typically $s \approx 3\text{--}5$), while remaining unrelated to the remaining $M-s$ probes---where prepending an irrelevant long demonstration can even introduce mild negative context-length interference $-\delta$.

\begin{theorem}[Sparse-Transfer Dilution Law]
\label{thm:dilution}
Consider an $M$-probe panel under an $s$-sparse transfer mixture ($s \ll M$): for a high-transfer candidate $z^+$, there exists an unknown relevant subset $S \subset [M]$ with $|S|=s$ such that $\Delta_j \sim \mathcal{N}(\mu, \sigma^2)$ ($\mu > 0$) for $j \in S$, and $\Delta_j \sim \mathcal{N}(-\delta, \sigma^2)$ ($\delta \ge 0$) for $j \notin S$. For a non-transferable candidate $z^-$, $\Delta_j \sim \mathcal{N}(-\delta, \sigma^2)$ for all $j \in [M]$.
Define the signal contrast $\Delta\mu \triangleq \mu + \delta$ and standardized separation $\mathrm{SNR}(\hat{R}) \triangleq (\E[\hat{R}(z^+)] - \E[\hat{R}(z^-)]) / \sqrt{\mathrm{Var}(\hat{R})}$. Then:
\begin{enumerate}
  \item \textbf{Full Mean Collapses:} $\hat{R}_{\mathrm{mean}}(z) = \frac{1}{M}\sum_{j=1}^M \Delta_j$ satisfies
  \begin{equation}
    \mathrm{SNR}_{\mathrm{mean}}(M) = \frac{s}{\sqrt{M}}\cdot\frac{\Delta\mu}{\sigma} \xrightarrow{M\to\infty} 0,
  \end{equation}
  and whenever $\delta > \frac{s}{M-s}\mu$, $\E[\hat{R}_{\mathrm{mean}}(z^+)] < 0$.
  \item \textbf{Top-$k$ Preserves $\Omega(\sqrt{M/s})$ Gain:} Let $\Delta_{(1)} \ge \dots \ge \Delta_{(M)}$ be order statistics and $\hat{R}_{\mathrm{top}\text{-}k}(z) = \frac{1}{k}\sum_{r=1}^k \Delta_{(r)}$. When $k = s$ and $\Delta\mu \ge 2\sigma\sqrt{2\log(eM/s)}$, we have
  \begin{equation}
    \mathrm{SNR}_{\mathrm{top}\text{-}s} \ge \frac{1}{2}\sqrt{s}\,\frac{\Delta\mu}{\sigma} = \Omega\!\left(\sqrt{s}\,\frac{\Delta\mu}{\sigma}\right),
  \end{equation}
  at least an $\Omega(\sqrt{M/s})$ SNR gain over full mean. Conversely, for any $k \ge s$, $\E[\hat{R}_{\mathrm{top}\text{-}k}(z^+) - \hat{R}_{\mathrm{top}\text{-}k}(z^-)] \le \frac{s}{k}\Delta\mu$, and for linear windows $k = \alpha M$ ($\alpha \in (0,1]$), $\mathrm{SNR}_{\mathrm{top}\text{-}k} = O(\frac{s}{\sqrt{k}}\frac{\Delta\mu}{\sigma})$.
\end{enumerate}
\end{theorem}

\textbf{Empirical Verification of \Cref{thm:dilution}.}
Independently on $435$ Round-5 proposals ($\times 32$ probes), $50\%$ of positive transfer energy concentrates in a median of $4.0$ probes (Top-4 captures $62.0\%$, mean excess kurtosis $-0.07$), while the bottom-24 irrelevant probes show negative drift ($-0.0166$), pulling even Top-25\% tasks to a negative full mean ($-0.0040$).
Across $k \in \{1, 2, 4, 8, 16, 32\}$ (\Cref{fig:theory}b), Cohen's $d$ between \method{} and R-Zero stays strong at $k=1..4$ ($+0.1805 \to +0.1313$), vanishes at $k=16$ ($+0.0020$), and \emph{flips sign} to $-0.0863$ at $k=32$ (explained by heterogeneous drift $\delta_+ > \delta_-$ in \Cref{app:proofs}), directly predicting our Top-$k$ ablation (\Cref{sec:ablation}).

\subsection{The \method{} Self-Play Algorithm}
\label{sec:alg}

\method{} embeds $\Rgen$ in a four-step dual-policy loop (\Cref{fig:method}, \Cref{alg:grsp}):
(1) $\pi_P^{(t)}$ generates $N=512$ deduplicated, benchmark-decontaminated candidates using high-$\Rgen$ exemplars, verified via $n=16$ solver rollouts;
(2) each verified $z_i$ is scored via batch-centered Top-4 tail gain against $M=32$ probes sampled from $\Bank^{(t)}$ ($|\Bank|=240$):
\begin{equation}
\label{eq:rgen}
\Rgen(z_i) = \mathrm{MeanTop}_4\!\big(\{\Delta_{ij}\}_{j=1}^{32}\big) - \mu_{\mathrm{batch}};
\end{equation}
(3) $\pi_P$ updates via RWR \citep{peters2007rwr} weighted by $\max(\Rgen, 0)$, and $\pi_S$ updates via KL-regularized GRPO on the Top-$60\%$ highest-$\Rgen$ tasks;
(4) newly discovered edge tasks ($1\text{--}2/16$ pass rate) refresh $\Bank^{(t)} \to \Bank^{(t+1)}$.
Notably, $\Bank^{(0)}$ can be seeded, \textbf{100\% Zero-Human} (self-bootstrapped), or \textbf{Code-Compass} (zero math probes; \Cref{sec:stress}).

\begin{algorithm}[tb]
\caption{Generalization-Rewarded Self-Play (\method)}
\label{alg:grsp}
\small
\begin{algorithmic}[1]
  \STATE {\bfseries Input:} Base LLM $\pi_0$; initial Frontier Bank $\Bank^{(0)}$ (seeded, zero-human, or cross-domain); rounds $T$; panel size $M=32$; $k=4$.
  \STATE Initialize $\pi_P^{(0)} \leftarrow \pi_0$, $\pi_S^{(0)} \leftarrow \pi_0$.
  \FOR{$t = 0, \dots, T-1$}
    \STATE Synthesize $N$ candidates $\{x_i\}_{i=1}^N \sim \pi_P^{(t)}$ using high-$\Rgen$ exemplars; deduplicate and n-gram filter.
    \STATE Sample $n=16$ rollouts per $x_i$ from $\pi_S^{(t)}$; keep verified solvable pairs $\mathcal{S}_t = \{(x_i, y_i^*)\}$.
    \STATE Sample probe panel $\mathcal{P}_t = \{q_j\}_{j=1}^M \subset \Bank^{(t)}$.
    \FOR{each $z_i = (x_i, y_i^*) \in \mathcal{S}_t$}
      \STATE Prefill KV-cache for $z_i$ once; evaluate tail gains $\{\Delta_{ij}\}_{j=1}^M$ via \eqref{eq:delta}.
      \STATE Compute $\Rgen(z_i) = \mathrm{MeanTop}_k(\Delta_{ij}) - \mu_{\mathrm{batch}}$.
    \ENDFOR
    \STATE Update $\pi_P^{(t+1)}$ via RWR on $\mathcal{S}_t$ with weights $\max(\Rgen(z_i), 0)$.
    \STATE Select Top-60\% of $\mathcal{S}_t$ by $\Rgen$ and update $\pi_S^{(t+1)}$ via KL-regularized GRPO.
    \STATE Refresh $\Bank^{(t+1)}$ with hard edge probes ($1\text{--}2/16$ pass rate).
  \ENDFOR
  \STATE {\bfseries Return:} Final solver $\pi_S^{(T)}$ and proposer $\pi_P^{(T)}$.
\end{algorithmic}
\end{algorithm}

%%%%%%%%%%%%%%%%%%%%%%%%%%%%%%%%%%%%%%%%%%%%%%%%%%%%%%%%%%%%%%%%%%%%%%%%%%%%%%%
% 4. EXPERIMENTS
%%%%%%%%%%%%%%%%%%%%%%%%%%%%%%%%%%%%%%%%%%%%%%%%%%%%%%%%%%%%%%%%%%%%%%%%%%%%%%%
\section{Experiments}
\label{sec:exp}

\begin{table*}[t]
\centering
\caption{\textbf{Main mathematical benchmark results (5-benchmark Math Avg, \%).}
All primary cross-method comparisons are strictly aligned at Round 5 (R5); all shaded rows denote \method{} variants.
\method{} outperforms all pass-rate baselines on every benchmark across both Qwen3-8B and GLM-4-9B-0414, maintains strong performance without human seed data (Zero-Human) or math probes (Code-Compass), and scales to $66.00\%$ over 23 rounds.}
\label{tab:main_math}
\vspace{0.2em}
\renewcommand{\arraystretch}{0.90}
\resizebox{\textwidth}{!}{%
\begin{tabular}{lccccccc}
\toprule
\textbf{Method} & \textbf{AIME 24} & \textbf{AIME 25} & \textbf{AMC 23} & \textbf{Olympiad} & \textbf{MATH-500} & \textbf{Math Avg} & $\mathbf{\Delta}$ \textbf{vs.\ Base} \\
\midrule
\multicolumn{8}{l}{\textit{\textbf{Qwen3-8B} — Strictly Aligned 5-Round Self-Play (R5)}} \\
Base (R0) & 24.17 & 16.25 & 58.75 & 48.19 & 81.80 & 45.83 & --- \\
EvoHeir (Rollback, R5) & 34.17 & 20.83 & 66.88 & 52.67 & 84.20 & 51.75 & $+5.92$ \\
R-Zero (50\% Pass-Rate, R5) & 37.29 & 23.96 & 71.25 & 58.18 & 87.60 & 55.66 & $+9.83$ \\
R-Quest (Validity + Dedup, R5) & 39.79 & 25.62 & 74.38 & 58.35 & 88.00 & 57.23 & $+11.40$ \\
\rowcolor{grspblue}
\method{} Code-Compass (0 Math Probes, R5) & 44.17 & 29.79 & 76.25 & 61.10 & 90.60 & 60.38 & $+14.55$ \\
\rowcolor{grspblue}
\method{} Zero-Human (0 Human Tasks, R5) & 43.96 & 29.58 & 76.88 & 61.45 & \textbf{91.20} & 60.61 & $+14.78$ \\
\rowcolor{grspblue}
\textbf{\method{} (Ours, R5)} & \textbf{46.04} & \textbf{30.00} & \textbf{84.69} & \textbf{63.68} & 89.60 & \textbf{62.80} & \textcolor{gainpos}{\textbf{+16.97}} \\
\midrule
\multicolumn{8}{l}{\textit{\textbf{Qwen3-8B} — Long-Horizon Self-Play Scaling (Extended Horizons)}} \\
R-Zero (50\% Pass-Rate, 10 Rounds) & 45.21 & 32.29 & 78.75 & 63.51 & 92.00 & 62.35 & $+16.52$ \\
\rowcolor{grspblue}
\method{} Zero-Human (10 Rounds) & 47.50 & 36.25 & \textbf{84.69} & \textbf{66.95} & 91.60 & 65.40 & $+19.57$ \\
\rowcolor{grspblue}
\textbf{\method{} (Final, 23 Rounds)} & \textbf{49.58} & \textbf{38.54} & 83.75 & 65.92 & \textbf{92.20} & \textbf{66.00} & \textcolor{gainpos}{\textbf{+20.17}} \\
\midrule
\multicolumn{8}{l}{\textit{\textbf{GLM-4-9B-0414} — Cross-Model Family Validation (Aligned R5)}} \\
Base (R0) & 7.08 & 5.42 & 38.75 & 32.01 & 65.60 & 29.77 & --- \\
R-Zero (50\% Pass-Rate, R5) & 8.75 & 5.42 & 36.25 & 29.43 & 65.80 & 29.13 & $-0.64$ \\
\rowcolor{grspblue}
\method{} Code-Compass (0 Math Probes, R5) & 8.96 & 8.54 & 43.12 & \textbf{37.35} & 70.20 & 33.63 & $+3.86$ \\
\rowcolor{grspblue}
\method{} Zero-Human (0 Human Tasks, R5) & \textbf{11.88} & 6.88 & 46.56 & 36.83 & 70.20 & 34.47 & $+4.70$ \\
\rowcolor{grspblue}
\textbf{\method{} (Ours, R5)} & 11.67 & \textbf{9.38} & \textbf{48.44} & 37.18 & \textbf{71.80} & \textbf{35.69} & \textcolor{gainpos}{\textbf{+5.92}} \\
\bottomrule
\end{tabular}%
}
\vspace{-0.4em}
\end{table*}

We evaluate four core questions: \textbf{(Q1)} cross-domain and cross-family gains over pass-rate self-play (\Cref{sec:main_res}); \textbf{(Q2)} probe independence under zero-human and cross-domain probes (\Cref{sec:stress}); \textbf{(Q3)} long-horizon scaling, bidirectional transfer, and Pass@32 capacity expansion (\Cref{sec:stress}); and \textbf{(Q4)} component ablations and reasoning efficiency (\Cref{sec:ablation}).

\subsection{Experimental Setup}
\label{sec:setup}

\textbf{Models and Domains.}
We evaluate \method{} across two distinct open-weight model families and two reasoning domains:
(1) \textbf{Mathematical Reasoning} on \textbf{Qwen3-8B} \citep{yang2025qwen3} and \textbf{GLM-4-9B-0414} \citep{glm2024chatglm}, and
(2) \textbf{Code Reasoning} on Qwen3-8B with sandboxed Python execution verification.
All primary cross-method comparisons are strictly aligned to \textbf{5 self-play rounds (R0$\to$R5)}; long-horizon scaling extends \method{} to \textbf{23 rounds (R23)} and zero-human self-play to \textbf{10 rounds (R10)}.

\textbf{Benchmarks and Evaluation Protocol.}
For mathematics, we evaluate five competition benchmarks: \textbf{AIME\,24} (avg@16), \textbf{AIME\,25} (avg@16), \textbf{AMC\,23} (avg@8), \textbf{OlympiadBench} (avg@8) \citep{he2024olympiadbench}, and \textbf{MATH-500} (pass@1) \citep{hendrycks2021math}.
For STEM extrapolation, we evaluate \textbf{GSM8K} \citep{cobbe2021gsm8k} and \textbf{Minerva Math} \citep{lewkowycz2022minerva}.
For code, we evaluate \textbf{HumanEval+}, \textbf{MBPP+} \citep{liu2023evalplus}, and \textbf{LiveCodeBench v5} \citep{jain2025livecodebench} (pass@1).
For capacity boundary analysis, we compute exact unbiased Pass@$k$ \citep{chen2021codex} up to $k=32$ on AIME\,24/25 and $k=16$ on AMC\,23.
All generated proposals undergo strict n-gram decontamination against every test benchmark.

\textbf{Baselines and Implementation.}
We compare against four representative self-play baselines under their respective paradigms:
(i) \textbf{R-Zero} \citep{huang2026rzero}, standard $50\%$ pass-rate self-play;
(ii) \textbf{R-Quest}, validity and deduplication-enhanced $50\%$ pass-rate self-play;
(iii) \textbf{EvoHeir}, pass-rate self-play with post-hoc validation rollback; and
(iv) \textbf{AZR} \citep{zhao2025azr}, execution-verified pass-rate self-play in the code domain.
For \method{}, each round generates $512$ candidates, scores them via Top-4 tail KV-cache gain ($M=32$ probes from a $240$-probe rolling bank), updates the proposer via RWR ($\mathrm{lr}=10^{-6}$), and trains the solver with KL-regularized GRPO ($\mathrm{lr}=10^{-6}$, $\beta_{\mathrm{KL}}=0.012$, $14$ steps, group size $n=16$, Top-60\% task selection). Full engineering details are provided in \Cref{app:impl}.

\begin{figure*}[t]
  \centering
  \includegraphics[width=0.77\textwidth]{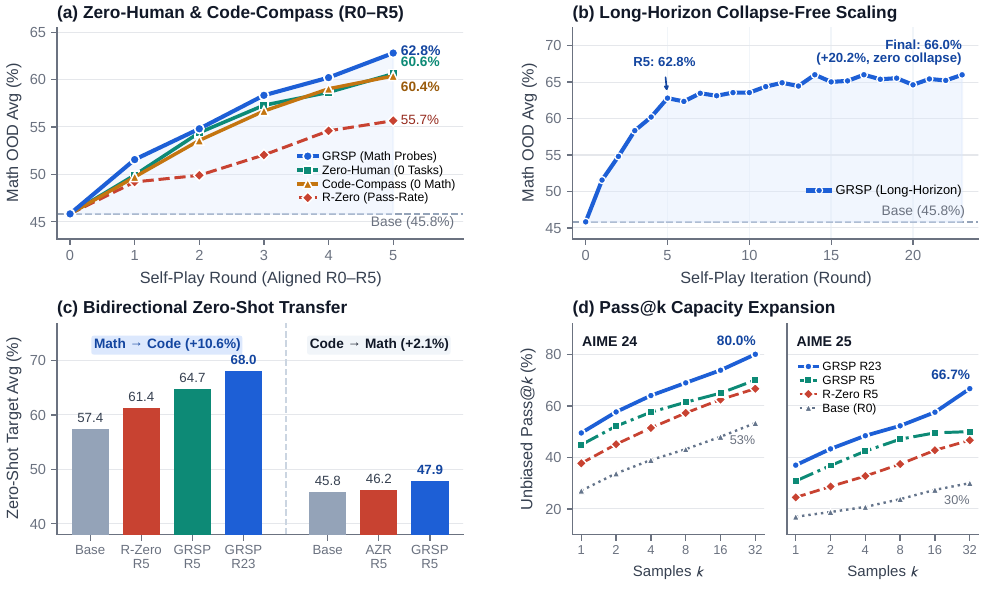}
  \vspace{-0.6em}
  \caption{\textbf{Four stress tests of generalization on Qwen3-8B.}
  \emph{(a)} Strictly aligned R0--R5 comparison: removing human seed tasks (Zero-Human, $60.6\%$) or math probes (Code-Compass, $60.4\%$) still outperforms R-Zero ($55.7\%$) by nearly $+5\%$.
  \emph{(b)} Long-horizon scaling: \method{} climbs smoothly past $20$ rounds to $66.0\%$ ($+20.2\%$) with zero performance collapse.
  \emph{(c)} Bidirectional zero-shot Math$\leftrightarrow$Code transfer (Math$\to$Code reaches $68.0\%$ at R23).
  \emph{(d)} Unbiased Pass@$k$ curves on AIME\,24/25 show genuine reasoning capacity expansion ($80.0\%/66.7\%$ at Pass@32).}
  \label{fig:gen}
  \vspace{-0.4em}
\end{figure*}

\subsection{Main Results Across Domains and Model Families}
\label{sec:main_res}

\textbf{Mathematical Reasoning (Qwen3-8B).}
\Cref{tab:main_math} and \Cref{fig:main}a show that \method{} achieves decisive, monotonic gains across all five rounds, reaching \textbf{62.80\%} 5-benchmark math average ($+16.97\%$ over Base).
It outperforms R-Zero ($55.66\%$) by \textbf{$+7.14\%$}, R-Quest ($57.23\%$) by \textbf{$+5.57\%$}, and EvoHeir ($51.75\%$) by \textbf{$+11.05\%$}, with the largest margins on the hardest competition benchmarks: AIME\,24 reaches $46.04\%$ ($+8.75\%$ over R-Zero) and AMC\,23 reaches $84.69\%$ ($+13.44\%$ over R-Zero).

\textbf{Proposer Evolution on a Fixed Round-0 Ruler.}
To verify that the proposer genuinely learns higher-transfer synthesis---rather than benefiting from a stronger solver---we score \emph{fresh proposals only} (Rounds 1--5) on a \textbf{frozen Round-0 Qwen3-8B solver and frozen Round-0 bank}.
In \Cref{fig:main}b (\Cref{tab:fixed_ruler}), \method{}'s unconditional transfer yield doubles ($1.19\!\to\!2.40\times 10^{-2}$, \textbf{$+101.7\%$}) and high-transfer output surges $2.51\times$ ($9.0\%\!\to\!22.7\%$).
Crucially, conditioning \emph{strictly on solvable proposals} (removing solvability gains), \method{}'s high-transfer share rises from $24.0\%$ to \textbf{$32.2\%$ ($+8.2$ pp)}, whereas R-Zero \emph{regresses} ($26.7\%\!\to\!20.0\%$, $-6.7$ pp) and EvoHeir regresses ($26.3\%\!\to\!24.0\%$), a $+14.9$ pp directional divergence in per-task quality.

\textbf{Cross-Model Family Generalization (GLM-4-9B-0414).}
Running the same 5-round protocol on GLM-4-9B-0414 (\Cref{fig:main}c, \Cref{tab:main_math}), R-Zero stagnates ($29.77\%\!\to\!29.13\%$), whereas \method{} climbs every round to \textbf{35.69\%} (\textbf{$+6.56\%$} over R-Zero), lifting every benchmark and zero-shot STEM ($62.39\%\!\to\!63.97\%$ vs.\ R-Zero $60.88\%$, $+3.09\%$).

\textbf{Cross-Domain Code Self-Play (Qwen3-8B).}
Applying \method{} directly to sandbox-verified Python synthesis (\Cref{fig:main}d, \Cref{tab:code_transfer}) yields consistent gains from $57.43\%$ to \textbf{61.43\%} ($+4.00\%$), surpassing AZR ($57.63\%$) by \textbf{$+3.80\%$} across HumanEval+ ($76.83\%$ vs.\ $71.95\%$), MBPP+ ($80.42\%$ vs.\ $75.93\%$), and LiveCodeBench v5 ($27.05\%$ vs.\ $25.00\%$).
\emph{Takeaway (Q1):} Replacing pass-rate rewards with $\Rgen$ yields consistent $+3.8\%$ to $+7.1\%$ gains across model families and verifiable domains while doubling the proposer's fixed-ruler generalization yield.

\begin{figure*}[t]
  \centering
  \includegraphics[width=0.81\textwidth]{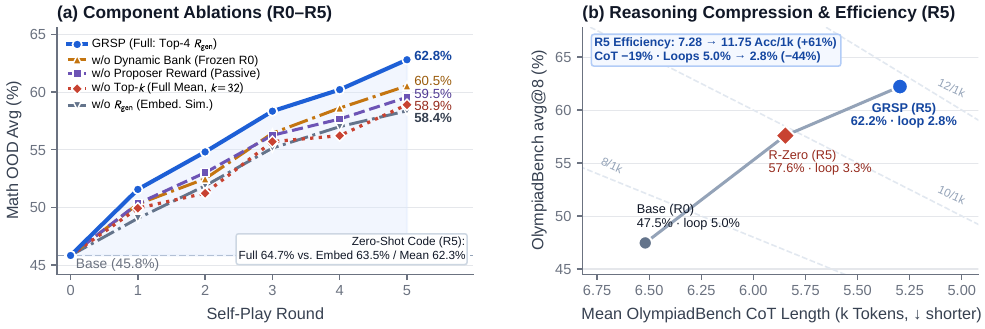}
  \vspace{-0.6em}
  \caption{\textbf{Ablations and reasoning efficiency mechanism (strictly R5-aligned).}
  \emph{(a)} Full 5-round component ablations show a clean hierarchy: $\text{\method{} (Full, 62.8\%)} > \text{Frozen Bank (60.5\%)} > \text{Passive Proposer (59.5\%)} > \text{Full Mean (58.9\%)} > \text{Embedding Sim.\ (58.4\%)}$.
  \emph{(b)} OlympiadBench avg@8 vs.\ mean CoT token length with iso-efficiency contours (Acc/1k tokens): \method{} (R5) simultaneously increases accuracy ($+14.8\%$), shortens CoT by $19\%$, lifts token efficiency by $+61\%$ ($7.28 \to 11.75$), and reduces repetition loops by $44\%$.}
  \label{fig:ablation}
  \vspace{-0.5em}
\end{figure*}

\begin{table}[t]
\centering
\caption{\textbf{Code self-play and bidirectional zero-shot cross-domain transfer (Qwen3-8B, \%).}
Top: code Pass@1 (in-domain code self-play and zero-shot Math$\to$Code).
Bottom: zero-shot Code$\to$Math 5-benchmark average.}
\label{tab:code_transfer}
\vspace{0.2em}
\renewcommand{\arraystretch}{0.88}
\resizebox{\columnwidth}{!}{%
\begin{tabular}{lcccc}
\toprule
\textbf{Model (Train Domain)} & \textbf{HE+} & \textbf{MBPP+} & \textbf{LCB v5} & \textbf{Avg} \\
\midrule
Base (Qwen3-8B) & 70.12 & 77.51 & 24.66 & 57.43 \\
\midrule
\multicolumn{5}{l}{\textit{In-Domain Code Self-Play (5 Rounds)}} \\
AZR (Code, R5) & 71.95 & 75.93 & 25.00 & 57.63 \\
\rowcolor{grspblue}
\textbf{\method{} (Code, R5)} & \textbf{76.83} & \textbf{80.42} & \textbf{27.05} & \textbf{61.43} \\
\midrule
\multicolumn{5}{l}{\textit{Zero-Shot Math $\to$ Code Transfer}} \\
R-Zero (Math, R5) & 75.61 & 81.75 & 26.70 & 61.35 \\
R-Zero (Math, R10) & 79.88 & 84.92 & 30.80 & 65.20 \\
\rowcolor{grspblue}
\method{} Code-Compass (Math, R5) & 78.05 & 84.13 & 30.00 & 64.06 \\
\rowcolor{grspblue}
\method{} (Math, R5) & 79.27 & 83.33 & 31.59 & 64.73 \\
\rowcolor{grspblue}
\method{} Zero-Human (Math, R5) & 79.27 & 85.45 & 31.93 & 65.55 \\
\rowcolor{grspblue}
\textbf{\method{} (Math, Final R23)} & \textbf{81.71} & 85.98 & \textbf{36.25} & \textbf{67.98} \\
\rowcolor{grspblue}
\textbf{\method{} Zero-Human (Math, R10)} & \textbf{82.32} & \textbf{88.10} & 33.86 & \textbf{68.09} \\
\midrule
\multicolumn{5}{l}{\textit{Zero-Shot Code $\to$ Math Transfer (5-Bench Math Avg)}} \\
\textbf{Model} & \textbf{AIME 24} & \textbf{AIME 25} & \textbf{Olymp.} & \textbf{Math Avg} \\
\midrule
Base (Qwen3-8B) & 24.17 & 16.25 & 48.19 & 45.83 \\
AZR (Code, R5) & 26.46 & 17.08 & 49.05 & 46.16 \\
\rowcolor{grspblue}
\textbf{\method{} (Code, R5)} & \textbf{30.63} & \textbf{17.29} & \textbf{51.12} & \textbf{47.90} \\
\bottomrule
\end{tabular}%
}
\vspace{-0.5em}
\end{table}

\subsection{Stress-Testing Generalization: Probe Independence, Scaling, Transfer, and Capacity}
\label{sec:stress}

\textbf{Probe Independence: Zero-Human and Cross-Domain Code-Compass.}
A natural question is whether \method{} relies on human-authored math probes in $\Bank^{(0)}$.
We test two extreme removals (\Cref{fig:gen}a, \Cref{tab:main_math}):
\begin{itemize}
  \item \textbf{Zero-Human Frontier (0 Human Tasks):} $\Bank^{(0)}$ is populated exclusively from self-generated problems filtered for $1\text{--}2/16$ pass rate. At R5, Zero-Human reaches \textbf{60.61\%} ($+4.95\%$ above R-Zero), and over 10 rounds climbs to \textbf{65.40\%} math OOD and \textbf{68.09\%} zero-shot code (\Cref{tab:code_transfer}; cross-family probe audit in \Cref{app:impl} confirms valid, progressively harder probes).
  \item \textbf{Code-Compass (0 Math Probes):} Math self-play proposals are scored \emph{exclusively} on unseen Python coding probes. At R5, Code-Compass reaches \textbf{60.38\%} math OOD ($+4.72\%$ above R-Zero) and \textbf{64.06\%} zero-shot code. Because natural-language math derivations (\texttt{\textbackslash boxed\{\}}) and Python programs (\texttt{def solve()}) share zero formatting template, this directly rules out surface format-matching confounds: $\Rgen$ selects tasks teaching shared algorithmic primitives (case decomposition, invariants, recurrences).
\end{itemize}
\emph{Takeaway (Q2):} Both Zero-Human and Code-Compass replicate $+4.5\%\text{--}5.3\%$ margins over R-Zero across \emph{both} Qwen3-8B and GLM-4-9B-0414 (\Cref{tab:main_math}: $34.47\%$ and $33.63\%$ vs.\ $29.13\%$), confirming that $\Rgen$ captures domain- and model-agnostic reasoning structure.

\textbf{Long-Horizon Stability and $2\times$ Efficiency (R10--R23).}
In \Cref{fig:gen}b, extending R-Zero to 10 rounds reaches only $62.35\%$---still \emph{below} \method{} at Round 5 ($62.80\%$, a \textbf{$2\times$ round efficiency} advantage).
At matched Round 10, Zero-Human \method{} ($65.40\%$) outperforms R-Zero ($62.35\%$) by \textbf{$+3.05$ pp}, and \method{} scales smoothly to \textbf{66.00\%} at R23 ($+3.65$ pp over R-Zero R10; STEM $72.14\%$, \Cref{tab:passk_stem}) with zero collapse.

\textbf{Bidirectional Zero-Shot Cross-Domain Transfer.}
\Cref{fig:gen}c and \Cref{tab:code_transfer} show that \method{} transfers strongly in both directions.
Pure math self-play lifts zero-shot code Pass@1 from $57.43\%$ to $64.73\%$ at R5 ($+3.38\%$ over R-Zero Math R5) and \textbf{67.98\%} at R23 (\textbf{$+10.55\%$}, with LiveCodeBench v5 surging $+11.59\%$ from $24.66\%$ to $36.25\%$).
Conversely, pure code self-play transfers zero-shot to the 5 math benchmarks ($45.83\% \to \mathbf{47.90\%}$, AIME\,24 $+6.46\%$), whereas AZR remains near Base ($46.16\%$).

\textbf{Reasoning Capacity Expansion (Pass@32).}
To test whether \method{} expands the underlying reasoning boundary rather than merely sharpening Pass@1 \citep{yue2025passk}, \Cref{fig:gen}d plots unbiased Pass@$k$ curves up to $k=32$ (\Cref{app:extended} includes AMC\,23).
At Pass@32, \method{} (R23) achieves \textbf{80.00\%} on AIME\,24 (vs.\ $53.33\%$ Base, $66.67\%$ R-Zero R5) and \textbf{66.67\%} on AIME\,25---more than \emph{doubling} Base ($30.00\%$) and outperforming R-Zero ($46.67\%$) by $+20.0\%$.
\emph{Takeaway (Q3):} \method{} scales stably over 23 rounds without collapse, transfers bidirectionally across Math$\leftrightarrow$Code, and expands the model's true Pass@32 reasoning frontier.

\subsection{Ablations and Mechanistic Analysis}
\label{sec:ablation}

\textbf{Component Ablations (R0--R5).}
\Cref{fig:ablation}a (\Cref{tab:ablation}) dissects four ablations over 5 rounds:
(1) \emph{w/o Dynamic Bank} (Frozen) drops $-2.26\%$ ($60.54\%$);
(2) \emph{w/o Proposer RWR} (Passive) drops $-3.25\%$ ($59.55\%$);
(3) \emph{w/o Top-$k$} (Full Mean, $k=32$) drops $-3.90\%$ ($58.90\%$) and $-2.42\%$ in Code ($62.31\%$), confirming \Cref{thm:dilution}; and
(4) \emph{w/o Forward $\Rgen$} (replacing $\Rgen$ with Top-4 Qwen3-8B embedding cosine similarity) suffers the largest drop of \textbf{$-4.43\%$} ($58.37\%$; Code $63.47\%$, LCB v5 $-3.18\%$), proving that implicit meta-gradient gain cannot be replaced by surface semantic similarity.

\textbf{Reasoning Compression and Anti-Degeneration Law.}
Analyzing $34{,}592$ trajectories on OlympiadBench and MATH-500 at aligned Round 5 (\Cref{fig:ablation}b, \Cref{tab:compression}) reveals a striking byproduct: unlike standard RL that often inflates response length \citep{liu2025drgrpo}, \method{} \emph{compresses} reasoning while raising accuracy.
Relative to Base, \method{} (R5) lifts OlympiadBench avg@8 from $47.46\%$ to $62.22\%$ while cutting mean CoT length by \textbf{$18.8\%$} ($6{,}519 \to 5{,}297$ tokens; MATH-500 $-30.6\%$), boosting efficiency by \textbf{$+61\%$} ($7.28 \to 11.75$ Acc/1k tokens, vs.\ $9.85$ for R-Zero), reducing truncation ($52.1\% \to 34.8\%$), and cutting repetition loops by \textbf{$44\%$} ($5.03\% \to 2.82\%$).
Because verbose meandering acts as context noise that lowers downstream tail gains $\Delta_j$, \method{} implicitly favors crisp, reusable reasoning without any explicit length penalty.
\emph{Takeaway (Q4):} Every component is essential, and optimizing $\Rgen$ naturally induces reasoning compression and anti-degeneration.

%%%%%%%%%%%%%%%%%%%%%%%%%%%%%%%%%%%%%%%%%%%%%%%%%%%%%%%%%%%%%%%%%%%%%%%%%%%%%%%
% 5. DISCUSSION & CONCLUSION
%%%%%%%%%%%%%%%%%%%%%%%%%%%%%%%%%%%%%%%%%%%%%%%%%%%%%%%%%%%%%%%%%%%%%%%%%%%%%%%
\section{Discussion and Conclusion}
\label{sec:conclusion}

We identified a core misalignment in LLM self-play: pass-rate rewards control only the reward-variance prefactor while ignoring transfer direction.
Replacing pass-rate rewards with \method{}---a domain-agnostic KV-cache Top-$k$ generalization reward grounded in implicit meta-gradients and sparse-transfer denoising---delivers collapse-free RSI across model families (Qwen3-8B, GLM-4-9B-0414), domains (Math$\leftrightarrow$Code), probe sources (seeded, zero-human, code), and 23 rounds, while expanding Pass@32 and compressing outputs.
Extending this cross-task transfer principle to formal verifiers, software engineering, and interactive tool environments offers a general path toward autonomous self-improvement.

%%%%%%%%%%%%%%%%%%%%%%%%%%%%%%%%%%%%%%%%%%%%%%%%%%%%%%%%%%%%%%%%%%%%%%%%%%%%%%%
% IMPACT STATEMENT
%%%%%%%%%%%%%%%%%%%%%%%%%%%%%%%%%%%%%%%%%%%%%%%%%%%%%%%%%%%%%%%%%%%%%%%%%%%%%%%
\section*{Impact Statement}
This paper advances the methodology of autonomous self-play for recursive self-improvement in large language models.
By replacing heuristic difficulty rewards with a principled cross-task generalization objective, our work reduces reliance on expensive human-curated post-training datasets and improves inference efficiency.
As with any method that enhances general capabilities of foundation models, standard dual-use and safety evaluation practices should accompany deployment of resulting models.

%%%%%%%%%%%%%%%%%%%%%%%%%%%%%%%%%%%%%%%%%%%%%%%%%%%%%%%%%%%%%%%%%%%%%%%%%%%%%%%
% REFERENCES
%%%%%%%%%%%%%%%%%%%%%%%%%%%%%%%%%%%%%%%%%%%%%%%%%%%%%%%%%%%%%%%%%%%%%%%%%%%%%%%
\bibliography{references}
\bibliographystyle{icml2026}

%%%%%%%%%%%%%%%%%%%%%%%%%%%%%%%%%%%%%%%%%%%%%%%%%%%%%%%%%%%%%%%%%%%%%%%%%%%%%%%
% APPENDIX
%%%%%%%%%%%%%%%%%%%%%%%%%%%%%%%%%%%%%%%%%%%%%%%%%%%%%%%%%%%%%%%%%%%%%%%%%%%%%%%
\newpage
\appendix
\onecolumn

\section{Complete Proofs of Theoretical Results}
\label{app:proofs}

\subsection{Proof of \Cref{prop:blindness} and \Cref{cor:modebias}}

\begin{proof}
Consider a candidate prompt $x$ with binary outcome reward $r(x, y) \in \{0, 1\}$ and current pass rate $p = p_\theta(x) = \E_{y \sim \pi_\theta(\cdot\mid x)}[r(x, y)] \in (0, 1)$.
Under baseline-subtracted REINFORCE or GRPO with group mean baseline $\hat{b} \to p$, the expected policy gradient is
\begin{equation}
  g_\theta(z) = \E_{y \sim \pi_\theta(\cdot\mid x)}\!\left[(r(x, y) - p)\,\nabla_\theta \log \pi_\theta(y \mid x)\right].
\end{equation}
Since $r \in \{0, 1\}$ is Bernoulli($p$), its variance is $\mathrm{Var}(r) = p(1 - p)$.
Writing the standardized advantage as $\tilde{A}(y) = \frac{r(x, y) - p}{\sqrt{p(1 - p)}}$ (which satisfies $\E[\tilde{A}] = 0$ and $\mathrm{Var}(\tilde{A}) = 1$), we obtain the exact factorization
\begin{equation}
  g_\theta(z) = \sqrt{p(1 - p)} \cdot \underbrace{\E_{y \sim \pi_\theta(\cdot\mid x)}\!\left[\tilde{A}(y)\,\nabla_\theta \log \pi_\theta(y \mid x)\right]}_{u_\theta(z)}.
\end{equation}
Substituting $g_\theta(z) = \sqrt{p(1-p)}\,u_\theta(z)$ into the first-order Taylor expansion of $\Vmeta(z; \theta)$ in \eqref{eq:vmeta}:
\begin{equation}
  \Vmeta(z; \theta) = \eta\,\langle g_\theta(z), \bar{g}_{\mathrm{eval}}\rangle + O(\eta^2)
  = \eta\,\sqrt{p_\theta(x)(1 - p_\theta(x))}\,\langle u_\theta(z), \bar{g}_{\mathrm{eval}}\rangle + O(\eta^2),
\end{equation}
which establishes \Cref{prop:blindness}.

For \Cref{cor:modebias}, notice that $\Rpass(z) = 1 - 2|p_\theta(x) - 0.5|$ (or $p_\theta(1-p_\theta)$) depends solely on the scalar $p_\theta(x)$ and is completely invariant to the direction of $u_\theta(z)$.
Consequently, for any two candidate tasks $z_1, z_2$ sharing equal pass rate $p_\theta(x_1) = p_\theta(x_2) = 0.5$---even when $\langle u_\theta(z_1), \bar{g}_{\mathrm{eval}}\rangle > 0$ while $\langle u_\theta(z_2), \bar{g}_{\mathrm{eval}}\rangle \le 0$---we have $\Rpass(z_1) = \Rpass(z_2) = 1$.
Hence maximizing $\E_{z \sim q_\phi}[\Rpass(z)] - \lambda\,\mathrm{KL}(q_\phi \| q_{\mathrm{ref}})$ concentrates probability mass on whichever $p_\theta \approx 0.5$ task modes have higher prior likelihood under $q_{\mathrm{ref}}$ (lower KL generation cost), regardless of their transfer alignment $\langle u_\theta(z), \bar{g}_{\mathrm{eval}}\rangle$.
\end{proof}

\subsection{Proof of \Cref{thm:proxy} and \Cref{cor:speedup}}

\begin{proof}
Following the implicit gradient-descent characterization of Transformer self-attention \citep{vonoswald2023transformers,dai2023why,ahn2023transformers}, consider a linearized attention layer with query, key, and value projections $(W_Q, W_K, W_V)$ operating on a concatenation of in-context demonstration $z=(x, y^*)$ and probe query $x_j$.
Denoting the baseline attention output without demonstration by $h_0(x_j) = W_{\mathrm{fast}}\phi(x_j)$, prepending $z$ appends key-value outer products to the attention sum:
\begin{equation}
  h(x_j; z) = \big(W_{\mathrm{fast}} + \Delta W_{\mathrm{ICL}}(z)\big)\phi(x_j),
  \qquad
  \Delta W_{\mathrm{ICL}}(z) = -\alpha \nabla_{W_{\mathrm{fast}}} \mathcal{L}_{\mathrm{fast}}(W_{\mathrm{fast}}; z),
\end{equation}
where $\alpha > 0$ absorbs the attention normalization scale and $\mathcal{L}_{\mathrm{fast}}$ is the effective in-context objective induced by $(x, y^*)$.
Let $\mathcal{L}_{\mathrm{tail}}(W; q_j) = -\frac{1}{|y_{j,\mathrm{tail}}^*|}\log \pi_W(y_{j,\mathrm{tail}}^* \mid x_j)$ denote the tail negative log-likelihood on probe $q_j$.
Expanding $\mathcal{L}_{\mathrm{tail}}(W_{\mathrm{fast}} + \Delta W_{\mathrm{ICL}}(z); q_j)$ to first order in $\alpha$:
\begin{align}
  \Delta_j(z) &= \mathcal{L}_{\mathrm{tail}}(W_{\mathrm{fast}}; q_j) - \mathcal{L}_{\mathrm{tail}}(W_{\mathrm{fast}} + \Delta W_{\mathrm{ICL}}(z); q_j) \nonumber \\
  &= -\langle \nabla_W \mathcal{L}_{\mathrm{tail}}(W_{\mathrm{fast}}; q_j),\, \Delta W_{\mathrm{ICL}}(z) \rangle + O(\alpha^2) \nonumber \\
  &= \alpha\,\langle g_{\mathrm{fast}}(z),\, g_{\mathrm{fast}}(q_j)\rangle + O(\alpha^2),
\end{align}
where $g_{\mathrm{fast}}(\cdot) = -\nabla_W \mathcal{L}_{\mathrm{fast}}(W_{\mathrm{fast}}; \cdot)$.
Decomposing full-sequence gradients into shared formatting/template components and problem-specific reasoning components, $g_{\mathrm{full}} = g_{\mathrm{fmt}} + g_{\mathrm{skill}}$, evaluating only the post-\texttt{</think>} derivation tail suppresses $g_{\mathrm{fmt}}$ (which is concentrated in opening boilerplate and restatement tokens), thereby raising the relative weight of $\langle g_{\mathrm{skill}}(z), g_{\mathrm{skill}}(q_j)\rangle$.

For \Cref{cor:speedup}, let $L_z$ be the prefix length of candidate $z$ and $L_q$ the suffix length of probe $q_j$.
With KV-cache sharing across the $M$ probes, scoring one candidate costs $O(L_z + M L_q)$ forward FLOPs with zero activation storage or backward passes, whereas exact TracIn requires computing and projecting parameter gradients for each candidate ($O(C_{\mathrm{bwd}})$ per candidate, $\approx 3\times$ forward cost plus full gradient projection overhead across layers). Empirically on Qwen3-8B, scoring $512$ candidates $\times 32$ probes takes $\sim\!2$ minutes in forward KV-cache mode, representing a $\sim\!100\times$ wall-clock speedup over exact backward TracIn attribution.
\end{proof}

\subsection{Proof of \Cref{thm:dilution}}

\begin{proof}
Under the $s$-sparse mixture model, for a transferable candidate $z^+$:
\begin{equation}
  \Delta_j \stackrel{\text{ind.}}{\sim}
  \begin{cases}
    \mathcal{N}(\mu, \sigma^2), & j \in S \quad (|S| = s), \\
    \mathcal{N}(-\delta, \sigma^2), & j \notin S \quad (M - s \text{ probes}),
  \end{cases}
\end{equation}
while for a non-transferable candidate $z^-$, $\Delta_j \stackrel{\text{i.i.d.}}{\sim} \mathcal{N}(-\delta, \sigma^2)$ for all $j \in [M]$.

\paragraph{Part 1 (Full Mean Collapse).}
Let $\Delta\mu \triangleq \mu + \delta > 0$. The mean estimator $\hat{R}_{\mathrm{mean}}(z) = \frac{1}{M}\sum_{j=1}^M \Delta_j$ has exact moments:
\begin{align}
  \E[\hat{R}_{\mathrm{mean}}(z^+)] &= \frac{s}{M}\mu - \frac{M-s}{M}\delta, &
  \E[\hat{R}_{\mathrm{mean}}(z^-)] &= -\delta, \\
  \mathrm{Var}(\hat{R}_{\mathrm{mean}}(z^+)) &= \mathrm{Var}(\hat{R}_{\mathrm{mean}}(z^-)) = \frac{\sigma^2}{M}.
\end{align}
Note first that whenever $\delta > \frac{s}{M-s}\mu$, $\E[\hat{R}_{\mathrm{mean}}(z^+)] < 0$, so even transferable tasks receive negative mean gain.
Moreover, the standardized separation between $z^+$ and $z^-$ is
\begin{equation}
  \mathrm{SNR}_{\mathrm{mean}}(M)
  = \frac{\E[\hat{R}_{\mathrm{mean}}(z^+)] - \E[\hat{R}_{\mathrm{mean}}(z^-)]}{\sigma / \sqrt{M}}
  = \frac{s}{\sqrt{M}} \cdot \frac{\Delta\mu}{\sigma} \xrightarrow{M\to\infty} 0.
\end{equation}

\paragraph{Part 2 (Top-$k$ Preservation via Gaussian Poincar\'e Inequality and Stein's Lemma).}
For $z^-$, write $\Delta_j(z^-) = -\delta + Z_j$ with $Z_j \stackrel{\text{i.i.d.}}{\sim} \mathcal{N}(0, \sigma^2)$. For any $\lambda > 0$, Jensen's inequality and a union bound over all $\binom{M}{s}$ subsets $A \subset [M]$ of size $s$ yield
\begin{equation}
  \exp\!\big(\lambda(\E[\hat{R}_{\mathrm{top}\text{-}s}(z^-)] + \delta)\big)
  \le \E\!\left[\max_{|A|=s}\exp\!\left(\frac{\lambda}{s}\sum_{j\in A} Z_j\right)\right]
  \le \binom{M}{s}\exp\!\left(\frac{\lambda^2\sigma^2}{2s}\right).
\end{equation}
Taking logarithms, optimizing $\lambda = \frac{1}{\sigma}\sqrt{2s\log\binom{M}{s}}$, and using $\binom{M}{s} \le (eM/s)^s$ gives the non-asymptotic bound $\E[\hat{R}_{\mathrm{top}\text{-}s}(z^-)] \le -\delta + \sigma\sqrt{2\log(eM/s)}$.
For $z^+$, since $\frac{1}{s}\sum_{j \in S}\Delta_j(z^+) \le \hat{R}_{\mathrm{top}\text{-}s}(z^+)$ deterministically, we have $\E[\hat{R}_{\mathrm{top}\text{-}s}(z^+)] \ge \mu$.
Under $\Delta\mu = \mu + \delta \ge 2\sigma\sqrt{2\log(eM/s)}$, the expected separation satisfies
\begin{equation}
  \E[\hat{R}_{\mathrm{top}\text{-}s}(z^+) - \hat{R}_{\mathrm{top}\text{-}s}(z^-)]
  \ge \Delta\mu - \sigma\sqrt{2\log(eM/s)}
  \ge \frac{1}{2}\Delta\mu.
\end{equation}
To bound the variance non-asymptotically \emph{without} assuming independence of order statistics, observe that $f(x_1,\dots,x_M) = \frac{1}{k}\sum_{r=1}^k x_{(r)}$ is convex and differentiable almost everywhere with $\partial_j f(x) = \frac{1}{k}\mathbf{1}\{j \in \mathrm{top}\text{-}k(x)\}$, hence $\|\nabla f(x)\|_2 = 1/\sqrt{k}$ almost everywhere.
By the Gaussian Poincar\'e inequality for independent $\mathcal{N}(\cdot, \sigma^2)$ coordinates,
\begin{equation}
  \mathrm{Var}(\hat{R}_{\mathrm{top}\text{-}k}(z)) \le \sigma^2\,\E[\|\nabla f(\Delta)\|_2^2] = \frac{\sigma^2}{k}.
\end{equation}
Setting $k = s$ immediately yields $\mathrm{SNR}_{\mathrm{top}\text{-}s} \ge \frac{1}{2}\sqrt{s}\,\frac{\Delta\mu}{\sigma} = \Omega(\sqrt{s}\,\frac{\Delta\mu}{\sigma})$, at least an $\Omega(\sqrt{M/s})$ SNR improvement over $\mathrm{SNR}_{\mathrm{mean}}(M) = \frac{s}{\sqrt{M}}\frac{\Delta\mu}{\sigma}$.

For general $k \ge s$, coupling $\Delta^+$ and $\Delta^-$ via the same Gaussian noise vector ($\Delta^+ = \Delta^- + \Delta\mu\,\mathbf{1}_S$) yields pointwise $\frac{1}{k}\sum_{j\in A}\Delta_j^+ = \frac{1}{k}\sum_{j\in A}\Delta_j^- + \frac{|A\cap S|}{k}\Delta\mu \le \hat{R}_{\mathrm{top}\text{-}k}(z^-) + \frac{s}{k}\Delta\mu$ for every $|A|=k$, hence $\E[\hat{R}_{\mathrm{top}\text{-}k}(z^+) - \hat{R}_{\mathrm{top}\text{-}k}(z^-)] \le \frac{s}{k}\Delta\mu$.
To lower-bound the variance, let $L = \frac{1}{\sqrt{M}}\sum_{j=1}^M (\Delta_j - \E[\Delta_j]) \sim \mathcal{N}(0, \sigma^2)$. By Stein's lemma (Gaussian integration by parts) and $\sum_{j=1}^M \partial_j f(\Delta) = 1$ almost everywhere,
\begin{equation}
  \mathrm{Cov}(\hat{R}_{\mathrm{top}\text{-}k}(z), L) = \frac{\sigma^2}{\sqrt{M}}\,\E\!\left[\sum_{j=1}^M \partial_j f(\Delta)\right] = \frac{\sigma^2}{\sqrt{M}},
\end{equation}
so Cauchy--Schwarz yields $\mathrm{Var}(\hat{R}_{\mathrm{top}\text{-}k}(z)) \ge \mathrm{Cov}(\hat{R}_{\mathrm{top}\text{-}k}(z), L)^2/\mathrm{Var}(L) = \sigma^2/M$ for all $1 \le k \le M$.
In particular, for any linear window $k = \alpha M$ ($\alpha \in (0,1]$), $\mathrm{Var}(\hat{R}_{\mathrm{top}\text{-}k}(z)) \in [\frac{\alpha\sigma^2}{k}, \frac{\sigma^2}{k}] = \Theta(\sigma^2/k)$, giving the exact dilution bound $\mathrm{SNR}_{\mathrm{top}\text{-}k} \le \frac{s}{\sqrt{\alpha k}}\frac{\Delta\mu}{\sigma} = O(\frac{s}{\sqrt{k}}\frac{\Delta\mu}{\sigma})$.
\end{proof}

\begin{remark}[Sign Reversal at Full Mean under Heterogeneous Drift]
\label{rem:signflip}
When high-transfer solutions $z^+$ are richer and longer than mechanical tasks $z^-$, their context-length interference on irrelevant probes satisfies $\delta_+ > \delta_-$.
Then even after batch centering, the full-mean contrast is $\E[\hat{R}_{\mathrm{mean}}(z^+) - \hat{R}_{\mathrm{mean}}(z^-)] = \frac{s}{M}(\mu + \delta_+) - (\delta_+ - \delta_-)$, which strictly flips negative whenever $M > s\frac{\mu + \delta_+}{\delta_+ - \delta_-}$, directly explaining the empirical sign reversal to Cohen's $d = -0.0863$ at $k=32$ in \Cref{fig:theory}b.
\end{remark}

%%%%%%%%%%%%%%%%%%%%%%%%%%%%%%%%%%%%%%%%%%%%%%%%%%%%%%%%%%%%%%%%%%%%%%%%%%%%%%%
\section{Implementation Details and Evaluation Protocols}
\label{app:impl}

\begin{table}[ht]
\centering
\caption{\textbf{Core hyperparameters of \method{}.} All experiments share the same core scoring and self-play structure across Qwen3-8B and GLM-4-9B-0414.}
\label{tab:hparams}
\vspace{0.3em}
\resizebox{\textwidth}{!}{%
\begin{tabular}{ll}
\toprule
\textbf{Component / Parameter} & \textbf{Setting} \\
\midrule
Proposals per round ($N$) & $512$ candidates (with top-$\Rgen$ few-shot exemplars) \\
Solver verification rollouts ($n$) & $16$ per candidate (majority vote for math; unit-test sandbox for code) \\
Frontier Bank capacity ($|\Bank|$) & $240$ hard edge probes ($1\text{--}2/16$ solver pass rate), rolling refresh \\
Probe panel per scoring pass ($M$) & $32$ uniformly sampled from $\Bank^{(t)}$ \\
Top-$k$ aggregation window ($k$) & $k = 4$ (post-\texttt{</think>} tail token log-prob gain, batch-centered) \\
Proposer update (RWR) & Weighted SFT with $w_i = \max(\Rgen(z_i), 0)$, $\mathrm{lr} = 1.0 \times 10^{-6}$ \\
Solver update (Filtered GRPO) & Top-$60\%$ highest-$\Rgen$ solvable tasks, $\mathrm{lr} = 1.0 \times 10^{-6}$, $\beta_{\mathrm{KL}} = 0.012$, $14$ steps \\
Decontamination & Exact match + 13-gram overlap filter against all evaluation benchmarks \\
\bottomrule
\end{tabular}%
}
\end{table}

\paragraph{Evaluation Protocols.}
All mathematical benchmarks are evaluated with greedy/sampling decoding using $8{,}192$-token generation budget: AIME\,24 (30 problems, avg@16), AIME\,25 (30 problems, avg@16), AMC\,23 (40 problems, avg@8), OlympiadBench (581 problems, avg@8), and MATH-500 (500 problems, pass@1).
Code benchmarks are evaluated in isolated Python execution sandboxes: HumanEval+ (164 tasks, pass@1), MBPP+ (378 tasks, pass@1), and LiveCodeBench v5 (880 tasks, pass@1).
Unbiased Pass@$k$ is computed via the standard estimator $1 - \binom{n-c}{k}/\binom{n}{k}$ \citep{chen2021codex} from $n=32$ rollouts on AIME\,24/25 and $n=16$ rollouts on AMC\,23.

\paragraph{Compute Overhead and $100\times$ Scoring Speedup.}
On $8\times\text{H800}$ GPUs, scoring $512$ candidates against $32$ frontier probes via shared-prefix KV-cache takes $\sim\!2$ minutes per round, compared to $\sim\!3.5$ hours for exact backward TracIn gradient attribution ($\sim\!100\times$ wall-clock speedup). One full \method{} self-play round (proposal synthesis, $n=16$ verification rollouts, KV-cache scoring, Proposer RWR, and Solver GRPO) takes $\sim\!45$ minutes ($\sim\!6$ GPU-hours).

\paragraph{Math Verification and Rolling Frontier Bank Refresh.}
For newly synthesized mathematical proposals, we extract all non-empty \texttt{\textbackslash boxed\{\}} answers across the $n=16$ solver rollouts, designate the plurality (modal) answer as the pseudo-reference label, and count rollouts symbolically equivalent to it via \texttt{math\_verify}.
On hard frontier problems where most rollouts truncate before \texttt{\textbackslash boxed\{\}} or diverge across distinct intermediate errors, the modal cluster naturally falls in the $1\text{--}2/16$ regime.
At each round, existing Frontier Bank probes are re-evaluated against their stored reference answers; any probe whose solver pass rate exceeds $50\%$ is retired and replaced by newly discovered $1\text{--}2/16$ edge tasks with a verified solution trajectory.

\paragraph{Zero-Human Probe Safety and Cross-Family Audit.}
In the Zero-Human setting, self-bootstrapped frontier probes serve \emph{solely} as forward-only conditioning targets for computing $\Delta_j(z)$ and are never used as pseudo-labeled gradient sources for GRPO, preventing closed-loop label poisoning.
To directly audit probe validity and difficulty progression, we randomly sampled $60$ probes each from the Zero-Human R1, R5, and R10 rolling frontier banks and independently solved them with a distinct model family (GLM-4-9B-0414, $n=16$ samples): cross-family Pass@16 agreement remains high across all rounds (\textbf{$91.67\%$} at R1, \textbf{$91.67\%$} at R5, and \textbf{$75.00\%$} at R10), ruling out hallucination or label poisoning, while the fixed auditor's mean solve rate (avg@16) decreases monotonically from $45.83\%$ (R1) $\to 42.60\%$ (R5) $\to 24.06\%$ (R10), independently confirming that the rolling bank evolves toward genuinely harder solvable problems.

\FloatBarrier
%%%%%%%%%%%%%%%%%%%%%%%%%%%%%%%%%%%%%%%%%%%%%%%%%%%%%%%%%%%%%%%%%%%%%%%%%%%%%%%
\section{Extended Experimental Results}
\label{app:extended}

\begin{table}[ht]
\centering
\caption{\textbf{Per-benchmark component ablations on Qwen3-8B (strictly aligned R5, \%).} Every component contributes positively; replacing forward $\Rgen$ with Embedding Similarity causes the largest drop ($-4.43\%$ Math), followed by Full Mean ($-3.90\%$ Math, $-2.42\%$ zero-shot Code), confirming \Cref{thm:proxy,thm:dilution}.}
\label{tab:ablation}
\vspace{0.3em}
\resizebox{\textwidth}{!}{%
\begin{tabular}{lccccccc}
\toprule
\textbf{Variant (R5)} & \textbf{AIME 24} & \textbf{AIME 25} & \textbf{AMC 23} & \textbf{Olympiad} & \textbf{MATH-500} & \textbf{Math Avg} & \textbf{0-Shot Code} \\
\midrule
\rowcolor{grspblue}
\textbf{\method{} (Full, Top-4)} & \textbf{46.04} & \textbf{30.00} & \textbf{84.69} & \textbf{63.68} & 89.60 & \textbf{62.80} & \textbf{64.73} \\
w/o Dynamic Bank (Frozen) & 45.21 & 29.17 & 78.44 & 60.07 & \textbf{89.80} & 60.54 & 64.40 \\
w/o Proposer RWR (Passive) & 44.38 & 26.67 & 76.25 & 61.45 & 89.00 & 59.55 & 64.54 \\
w/o Top-$k$ (Full Mean, $k\!=\!32$) & 43.75 & 25.42 & 76.25 & 59.90 & 89.20 & 58.90 & 62.31 \\
w/o Forward $\Rgen$ (Embed.\ Sim., Top-4) & 41.25 & 28.54 & 73.75 & 59.90 & 88.40 & 58.37 & 63.47 \\
\bottomrule
\end{tabular}%
}
\end{table}

\begin{table}[ht]
\centering
\caption{\textbf{Fixed-ruler proposer generalization yield (Qwen3-8B, Rounds 1--5).}
All fresh proposals (excluding replay) from each method are evaluated using a \emph{frozen Round-0 Qwen3-8B solver and frozen Round-0 frontier bank}. High-transfer rate denotes the fraction of fresh proposals exceeding the Round-1 75th percentile ($0.0399$).}
\label{tab:fixed_ruler}
\vspace{0.3em}
\resizebox{\textwidth}{!}{%
\begin{tabular}{llcccccc}
\toprule
\textbf{Method} & \textbf{Metric} & \textbf{R1} & \textbf{R2} & \textbf{R3} & \textbf{R4} & \textbf{R5} & \textbf{R1$\to$R5} \\
\midrule
\rowcolor{grspblue}
\textbf{\method{} (Ours)} & Expected transfer yield ($\times 10^{-2}$) & 1.19 & 1.70 & 1.92 & 2.16 & \textbf{2.40} & \textbf{+101.7\%} \\
\rowcolor{grspblue}
\textbf{\method{} (Ours)} & Conditional mean gain (solvable only) & 0.0316 & 0.0331 & 0.0321 & 0.0330 & \textbf{0.0340} & \textbf{+7.6\%} \\
\rowcolor{grspblue}
\textbf{\method{} (Ours)} & High-transfer proposal rate ($>$R1 P75) & 9.0\% & 13.8\% & 14.2\% & 18.9\% & \textbf{22.7\%} & \textbf{2.51$\times$} \\
\rowcolor{grspblue}
\textbf{\method{} (Ours)} & Conditional high-transfer share (solvable) & 24.0\% & 27.0\% & 23.7\% & 28.9\% & \textbf{32.2\%} & \textbf{+8.2 pp} \\
\midrule
R-Quest & Expected transfer yield ($\times 10^{-2}$) & 1.21 & 1.13 & 1.41 & 1.46 & 1.52 & $+24.9\%$ \\
R-Quest & Conditional high-transfer share (solvable) & 23.0\% & 19.9\% & 24.0\% & 15.3\% & 26.9\% & $+3.9$ pp \\
R-Zero & Expected transfer yield ($\times 10^{-2}$) & 1.19 & 1.14 & 1.33 & 1.42 & 1.47 & $+23.5\%$ \\
R-Zero & Conditional high-transfer share (solvable) & 26.7\% & 25.5\% & 25.7\% & 24.6\% & 20.0\% & $-6.7$ pp \\
EvoHeir & Expected transfer yield ($\times 10^{-2}$) & 1.22 & 1.21 & 1.28 & 1.40 & 1.43 & $+17.5\%$ \\
EvoHeir & Conditional high-transfer share (solvable) & 26.3\% & 23.8\% & 22.9\% & 24.3\% & 24.0\% & $-2.3$ pp \\
\bottomrule
\end{tabular}%
}
\end{table}

\begin{table}[ht]
\centering
\caption{\textbf{Complete Pass@$k$ capacity expansion and STEM extrapolation results (Qwen3-8B, \%).}}
\label{tab:passk_stem}
\vspace{0.3em}
\resizebox{\textwidth}{!}{%
\begin{tabular}{lccccccc}
\toprule
& \multicolumn{4}{c}{\textbf{High-$k$ Capacity Boundary}} & \multicolumn{3}{c}{\textbf{STEM Extrapolation}} \\
\cmidrule(lr){2-5} \cmidrule(lr){6-8}
\textbf{Model} & \textbf{AIME 24@32} & \textbf{AIME 25@32} & \textbf{AMC 23@16} & \textbf{High-$k$ Avg} & \textbf{GSM8K} & \textbf{Minerva} & \textbf{STEM Avg} \\
\midrule
Base (Qwen3-8B) & 53.33 & 30.00 & 72.50 & 51.94 & 94.77 & 43.01 & 68.89 \\
R-Zero (R5) & 66.67 & 46.67 & 87.50 & 66.95 & 95.15 & 46.32 & 70.73 \\
R-Zero (R10) & 76.67 & 56.67 & 92.50 & 75.28 & --- & --- & --- \\
\rowcolor{grspblue}
\method{} (R5) & 70.00 & 50.00 & \textbf{95.00} & 71.67 & \textbf{95.53} & 47.43 & 71.48 \\
\rowcolor{grspblue}
\method{} Zero-Human (R10) & 76.67 & 56.67 & \textbf{95.00} & 76.11 & 95.30 & 47.43 & 71.36 \\
\rowcolor{grspblue}
\textbf{\method{} (Final, R23)} & \textbf{80.00} & \textbf{66.67} & 92.50 & \textbf{79.72} & 95.38 & \textbf{48.90} & \textbf{72.14} \\
\bottomrule
\end{tabular}%
}
\end{table}

\begin{table}[ht]
\centering
\caption{\textbf{Reasoning compression and anti-degeneration metrics} (measured over $34{,}592$ trajectories on OlympiadBench and MATH-500). Note that \Cref{tab:main_math} reports standard single-run evaluation ($63.68\%$ on OlympiadBench at R5), whereas this table reports the multi-sample reasoning-efficiency protocol avg@8 ($n=8$, $62.22\%$ at R5 and $66.82\%$ at R23).}
\label{tab:compression}
\vspace{0.3em}
\resizebox{\textwidth}{!}{%
\begin{tabular}{lcccccc}
\toprule
\textbf{Model} & \textbf{Oly.\ avg@8} & \textbf{Oly.\ Pass@8} & \textbf{Mean Tokens (Oly / M500)} & \textbf{Acc / 1k Tok} & \textbf{Trunc.\ Rate} & \textbf{Rep.\ Loop Rate} \\
\midrule
Base (Qwen3-8B) & 47.46\% & 59.72\% & 6,519 / 4,481 & 7.28 & 52.11\% & 5.03\% \\
R-Zero (R5) & 57.59\% & 67.47\% & 5,847 / 3,687 & 9.85 & 41.31\% & 3.27\% \\
\rowcolor{grspblue}
\textbf{\method{} (R5)} & \textbf{62.22\%} & \textbf{72.46\%} & \textbf{5,297 / 3,108} & \textbf{11.75} & \textbf{34.81\%} & \textbf{2.82\%} \\
\rowcolor{grspblue}
\textbf{\method{} (Final, R23)} & \textbf{66.82\%} & \textbf{76.25\%} & --- & --- & \textbf{26.89\%} & --- \\
\bottomrule
\end{tabular}%
}
\end{table}

\begin{table}[ht]
\centering
\caption{\textbf{Format-invariance control and depth-spanning attention fast-weight ($W_K, W_V$) gradient alignment across 12 evenly spaced layers of all 36 blocks ($N=80$ tasks $\times 32$ probes).} Top: $\Rgen$ tracks mathematical content rather than surface formatting. Middle/Bottom: forward Top-4 in-context gain aligns strongly with exact depth-spanning fast-weight gradients (both cosine and raw inner product), whereas full-mean and pass-rate rewards fail.}
\label{tab:proxies}
\vspace{0.3em}
\resizebox{\textwidth}{!}{%
\begin{tabular}{lcccc}
\toprule
\textbf{Control / Metric} & \textbf{Pearson $r$} & \textbf{$p$-value} & \textbf{Spearman $\rho$} & \textbf{Finding} \\
\midrule
\multicolumn{5}{l}{\textit{Format-Invariance vs.\ Content-Swap Control (Score Corr.\ with Original $\Rgen$)}} \\
\rowcolor{grspblue}
\textbf{Format-Perturbed} (strip markdown/bullets/headers) & \textbf{+0.9128} & $\mathbf{<10^{-30}}$ & \textbf{+0.9023} & Invariant (32-probe corr.\ $0.980$) \\
Content-Swapped (unrelated math content) & $-0.0574$ & $0.6131$ & $-0.0225$ & Zero correlation \\
\midrule
\multicolumn{5}{l}{\textit{Pairwise Depth-Spanning $W_K, W_V$ Alignment ($N=2{,}560$ Task--Probe Pairs, \eqref{eq:thm2})}} \\
\rowcolor{grspblue}
\textbf{Tail-Only $\Delta_j(z)$ vs.\ $W_K, W_V$ Cos.\ (12/36 layers)} & \textbf{+0.1932} & $\mathbf{6.0\!\times\!10^{-23}}$ & \textbf{+0.2848} & \textbf{$2\times$ $\rho$ over full-seq ($p<10^{-48}$)} \\
Full-Sequence $\Delta_j(z)$ vs.\ $W_K, W_V$ Cos.\ (12/36 layers) & $+0.0402$ & $0.0419$ & $+0.1447$ & Format prefix $g_{\mathrm{fmt}}$ dilutes signal \\
\rowcolor{grspblue}
\textbf{Tail-Only $\Delta_j(z)$ vs.\ Raw Inner Prod.\ $\langle g, g\rangle$} & $+0.0708$ & $3.4\!\times\!10^{-4}$ & \textbf{+0.2610} & \textbf{Exact Eq.\ \eqref{eq:thm2} ($p=4.0\!\times\!10^{-41}$)} \\
Full-Sequence $\Delta_j(z)$ vs.\ Raw Inner Prod.\ $\langle g, g\rangle$ & $-0.0338$ & $0.0873$ & $+0.1439$ & $1.8\times$ lower $\rho$ than tail-only \\
\midrule
\multicolumn{5}{l}{\textit{Task-Level Alignment with Depth-Spanning $W_K, W_V$ Gradients (12/36 layers, $N=80$ Tasks)}} \\
\rowcolor{grspblue}
\textbf{Forward Top-4 vs.\ $W_K, W_V$ Cosine (Ours)} & \textbf{+0.4068} & $\mathbf{1.8\!\times\!10^{-4}}$ & \textbf{+0.3955} & \textbf{Strong positive ($p<2\!\times\!10^{-4}$)} \\
\rowcolor{grspblue}
\textbf{Forward Top-4 vs.\ Raw Inner Prod.\ $\langle g, g\rangle$} & \textbf{+0.3054} & $\mathbf{5.9\!\times\!10^{-3}}$ & \textbf{+0.3759} & \textbf{Direct Eq.\ \eqref{eq:thm2} ($p=5.9\!\times\!10^{-4}$)} \\
$50\%$ Pass-Rate Difficulty Reward (Cos.\ / Inner Prod.) & $-0.0365$ / $+0.0221$ & $0.75$ / $0.85$ & $-0.0293$ / $-0.0036$ & Uncorrelated under both metrics \\
Full-Mean ($k=32$) Gain (Cos.) & $-0.1808$ & $0.1086$ & $-0.2112$ & Diluted (negative) \\
\bottomrule
\end{tabular}%
}
\end{table}

\begin{table}[ht]
\centering
\caption{\textbf{Matched-budget, difficulty-stratified real GRPO causal validation (Qwen3-8B, \%).} Starting from the identical checkpoint (\method{} R1, $51.56\%$), we partition self-proposed tasks bucket-for-bucket at matched solver pass rates into High-, Mid-, and Low-$\Rgen$ tertiles ($N=147$ each) and run identical $20$-step GRPO updates ($\mathrm{lr}=10^{-6}, \beta_{\mathrm{KL}}=0.012$). Higher forward $\Rgen$ directly produces larger real OOD gains after actual RL parameter updates.}
\label{tab:causal_grpo}
\vspace{0.3em}
\resizebox{\textwidth}{!}{%
\begin{tabular}{lcccccccc}
\toprule
\textbf{Training Tertile (20-step GRPO)} & \textbf{Mean Pass Rate} & \textbf{Mean $\Rgen$} & \textbf{AIME 24} & \textbf{AIME 24@16} & \textbf{AIME 25} & \textbf{AMC 23} & \textbf{Math Avg} & $\mathbf{\Delta}$ \textbf{vs.\ Start} \\
\midrule
Start Checkpoint (\method{} R1) & --- & --- & 33.33 & --- & 20.00 & 66.25 & 51.56 & --- \\
\rowcolor{grspblue}
\textbf{High $\Rgen$ ($N=147$)} & $0.423$ & $+0.0432$ & \textbf{41.88} & \textbf{66.67} & 25.42 & \textbf{74.38} & \textbf{57.61} & \textcolor{gainpos}{\textbf{+6.05}} \\
Mid $\Rgen$ ($N=147$) & $0.412$ & $+0.0296$ & 36.88 & 56.67 & \textbf{26.04} & \textbf{74.38} & 56.25 & $+4.69$ \\
Low $\Rgen$ ($N=147$) & $0.418$ & $+0.0192$ & 36.04 & 50.00 & 25.42 & 73.12 & 56.14 & $+4.58$ \\
\bottomrule
\end{tabular}%
}
\end{table}

\FloatBarrier
%%%%%%%%%%%%%%%%%%%%%%%%%%%%%%%%%%%%%%%%%%%%%%%%%%%%%%%%%%%%%%%%%%%%%%%%%%%%%%%
\section{Qualitative Examples of High- vs.\ Low-$\Rgen$ Problems}
\label{app:qualitative}

\Cref{tab:qualitative} contrasts representative problems with nearly identical solver pass rates ($5/16\text{--}10/16$) that receive high vs.\ low one-shot generalization scores $\Rgen$.
Even at matched difficulty, $\Rgen$ reliably separates problems teaching transferable mathematical techniques (modular inverses, Chinese Remainder Theorem, structured polynomial division) from narrow plug-and-chug calculations (direct binomial expansion, routine polynomial multiplication, coordinate distance formulas).

\begin{table}[ht]
\centering
\caption{\textbf{Representative high-$\Rgen$ vs.\ low-$\Rgen$ problems at matched solver pass rates.} Difficulty alone cannot distinguish these tasks, whereas $\Rgen$ cleanly prioritizes transferable reasoning structures.}
\label{tab:qualitative}
\vspace{0.3em}
\scriptsize
\begin{tabularx}{\textwidth}{lccX}
\toprule
\textbf{Tier} & \textbf{Pass Rate} & \textbf{Top-4 Gain} & \textbf{Problem Statement (Excerpt)} \\
\midrule
\rowcolor{grspblue}
High $\Rgen$ & $10/16$ & $+0.0579$ & Compute $10^{-1} \pmod{1001}$. Express your answer as a residue from $0$ to $1000$, inclusive. \emph{(Modular inverse / Euclidean algorithm)} \\
\rowcolor{grspblue}
High $\Rgen$ & $10/16$ & $+0.0572$ & Find the least positive integer leaving remainder $1 \pmod 2$, $2 \pmod 3$, $3 \pmod 4$, and $4 \pmod 5$. \emph{(CRT symmetry trick: $n+1 \equiv 0 \pmod{\mathrm{lcm}}$)} \\
\rowcolor{grspblue}
High $\Rgen$ & $5/16$ & $+0.0564$ & Let $n = x^2 + 2x + 17$ and $d = 2x + 5$. When dividing $n$ by $d$, the quotient is $x$ and remainder is $7$. Find $x$. \emph{(Algebraic division identity)} \\
\midrule
Low $\Rgen$ & $11/16$ & $+0.0130$ & What is the coefficient of $x^2 y^6$ in the expansion of $(\frac{3}{5}x - \frac{y}{2})^8$? \emph{(Routine single-formula binomial plug-in)} \\
Low $\Rgen$ & $8/16$ & $+0.0101$ & Expand $(x^{22} - 3x^5 + x^{-2} - 7)\cdot(5x^4)$. \emph{(Mechanical distributive arithmetic)} \\
Low $\Rgen$ & $7/16$ & $+0.0059$ & Find the distance from $(1,-1,2)$ to the line through $(-2,2,1)$ and $(-1,-1,3)$. \emph{(Direct 3D cross-product plug-in)} \\
\bottomrule
\end{tabularx}
\end{table}

\end{document}